\pdfoutput=1
\documentclass{article}

\usepackage{fix-cm}
\usepackage{iclr2027_conference,times}
\iclrfinalcopy

\usepackage{amsmath}
\usepackage{amssymb}
\usepackage{booktabs}
\usepackage{multirow}
\usepackage{graphicx}
\usepackage[table]{xcolor}
\usepackage{tikz}
\usetikzlibrary{arrows.meta}
\usepackage{url}
\usepackage{placeins}
\usepackage{capt-of}
\usepackage{algorithm}
\usepackage[noend]{algpseudocode}
\usepackage[hidelinks]{hyperref}
\usepackage[export]{adjustbox}
\usepackage{needspace}

\newcommand{\best}[1]{\textbf{#1}}

\newcommand{\pol}{\pi_{0}}
\newcommand{\student}{\pi_{\theta}}
\newcommand{\ctx}{c}
\newcommand{\logD}{\mathcal{D}}
\newcommand{\ratio}{\kappa}

\newcommand{\cd}{CD}
\newcommand{\opcd}{OPCD}
\newcommand{\cdup}{CDUP}

\newcommand{\qwen}{Qwen2.5-3B}
\newcommand{\llama}{Llama-3.2-3B}
\newcommand{\qwenfull}{Qwen2.5-3B-Instruct}
\newcommand{\llamafull}{Llama-3.2-3B-Instruct}
\newcommand{\ctxmodel}{GPT-5.6 Sol}

\definecolor{cardinal}{HTML}{8C1515}
\definecolor{paloalto}{HTML}{175E54}
\definecolor{sky}{HTML}{4298B5}
\definecolor{fog}{HTML}{DAD7CB}
\definecolor{stone}{HTML}{7F7776}
\definecolor{sandstone}{HTML}{D2C295}
\colorlet{oursrow}{cardinal!7!white}
\colorlet{refrow}{fog!45!white}
\colorlet{focuscol}{sky!11!white}

\usepackage[skins]{tcolorbox}
\newtcolorbox{insight}{
  enhanced, frame hidden, sharp corners,
  colback=fog!22!white,
  borderline west={2.5pt}{0pt}{cardinal},
  left=8pt, right=8pt, top=5pt, bottom=5pt, boxsep=0pt,
  before skip=6pt plus 2pt, after skip=10pt plus 2pt}
\newcommand{\takeaway}[1]{\begin{insight}\small\textbf{\color{cardinal}Takeaway.}\ #1\end{insight}}
\tcbuselibrary{listings,breakable}
\newtcblisting{promptbox}{
  listing only, breakable, enhanced, sharp corners,
  colback=black!4, colframe=black!22, boxrule=0.4pt,
  left=5pt, right=5pt, top=3pt, bottom=3pt, boxsep=0pt,
  before skip=6pt plus 2pt, after skip=8pt plus 2pt,
  listing options={basicstyle=\ttfamily\scriptsize, columns=fullflexible,
    keepspaces=true, breaklines=true, upquote=true, showstringspaces=false}}

\title{Environment-Free Learning from Agent \\Trajectories with Bottleneck Upsampling}

\newcommand{\schoollogo}[1]{\includegraphics[height=9pt,valign=t]{figures/logos/#1}}
\newcommand{\linkicon}[1]{\raisebox{-1pt}{\includegraphics[height=9pt]{figures/logos/#1}}}

\author{Shuyao Xu$^{1,2,3}$\quad Xinyu Zhu$^{1}$\quad Wei-Lin Chen$^{1}$\quad Zhepei Wei$^{1}$\quad Rongcan Pei$^{1}$ \\
\bfseries Kunjun Li$^{4}$\quad Tongyan Hu$^{2}$\quad Bryan Hooi$^{2}$\quad Yu Meng$^{1}$ \\[4pt]
$^{1}$\,\schoollogo{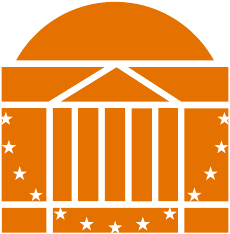}~University of Virginia\quad
$^{2}$\,\schoollogo{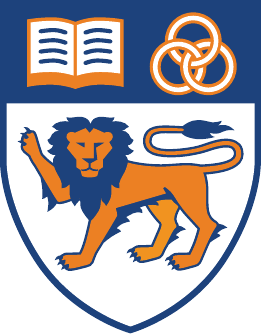}~National University of Singapore \\
$^{3}$\,\schoollogo{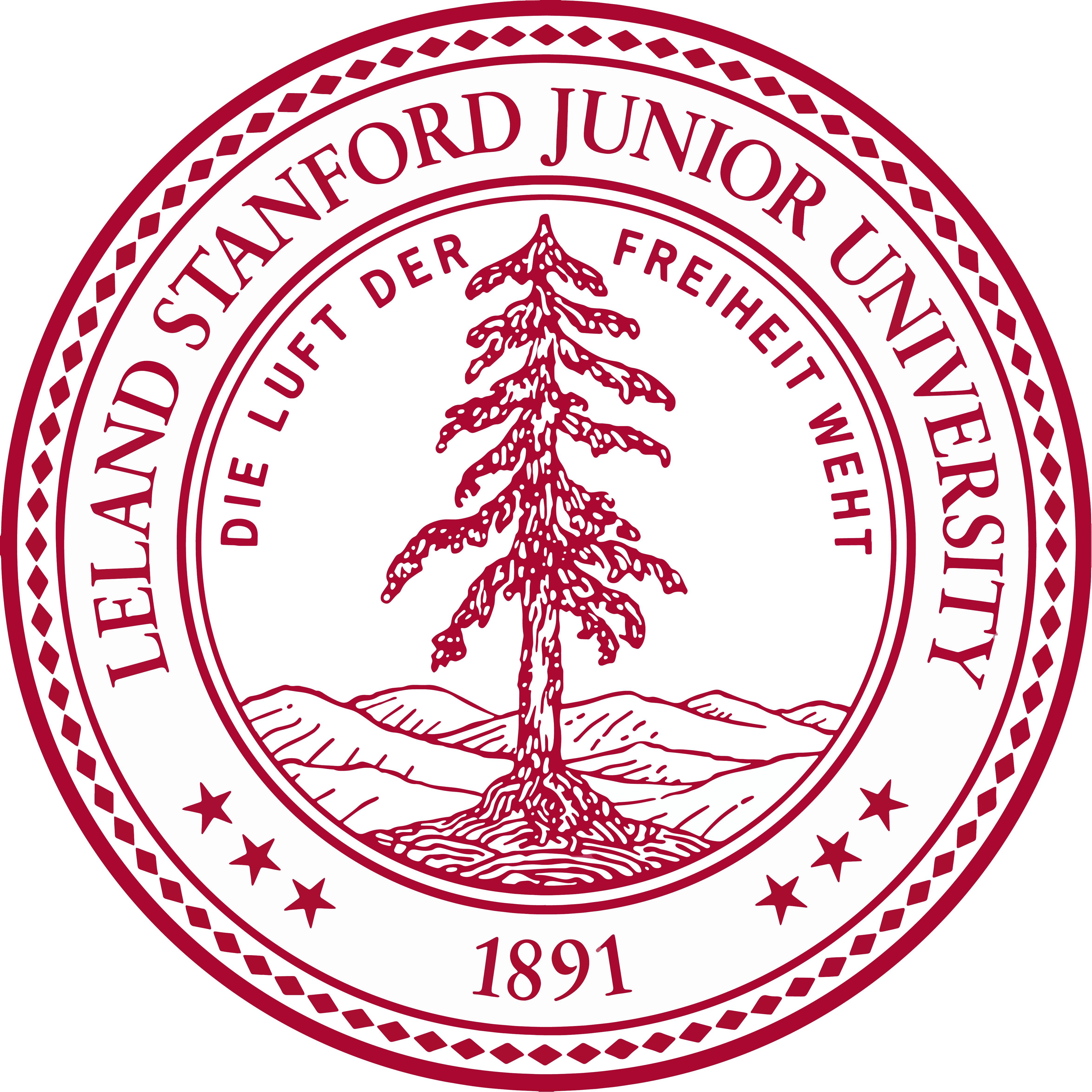}~Stanford University\quad
$^{4}$\,\schoollogo{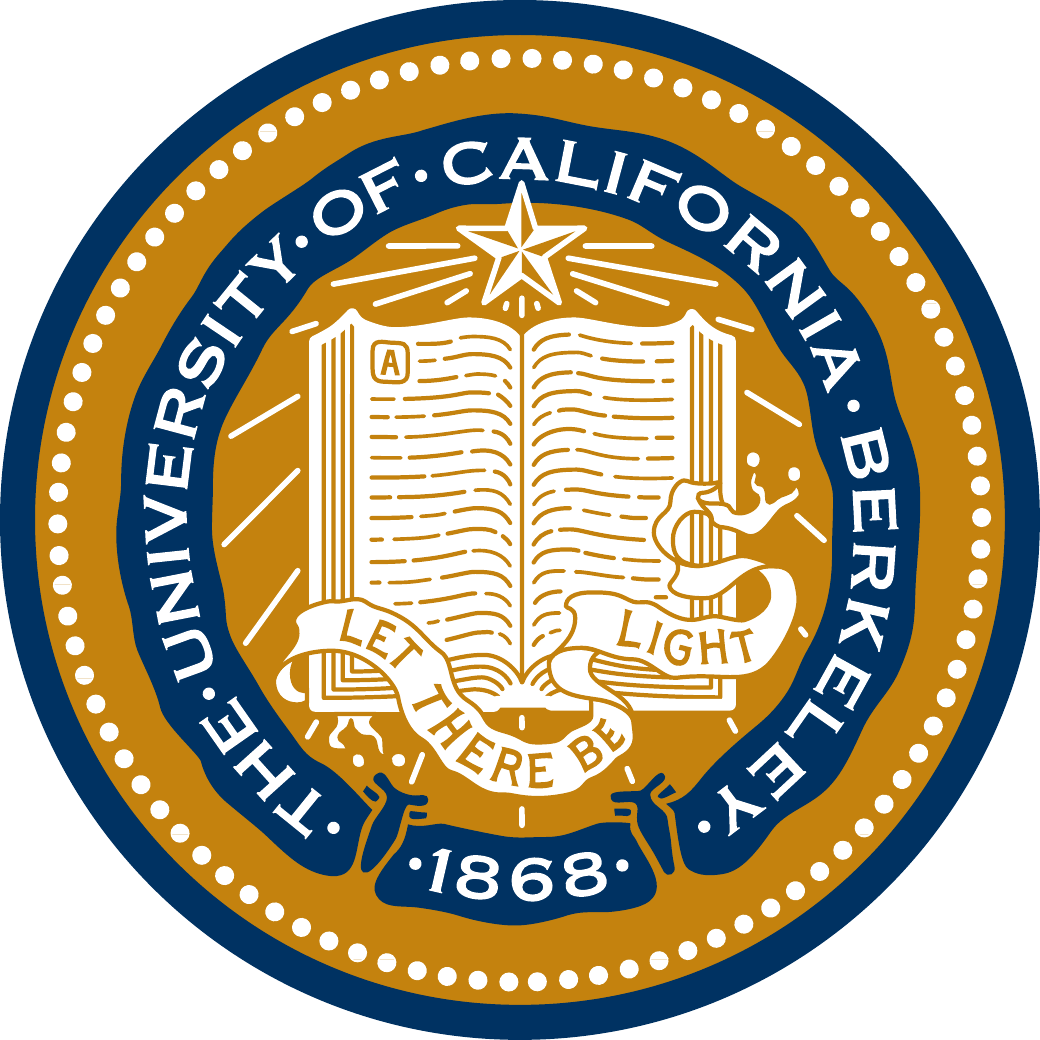}~University of California, Berkeley \\[4pt]
\hphantom{$^{1}$\,}\texttt{shuyao@stanford.edu}, \texttt{yumeng5@virginia.edu} \\[4pt]
\hphantom{$^{1}$\,}\linkicon{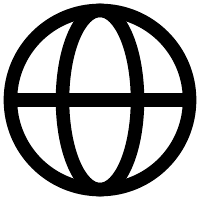}~\href{https://timxsy.com/cdup}{Project page}\quad
\linkicon{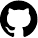}~\href{https://github.com/Tim-Siu/cdup}{Code}\quad
\linkicon{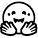}~\href{https://huggingface.co/collections/Tim-Xu/cdup-checkpoints-6acad8e36b97a2fd63b3220a}{Models}}

\begin{document}

\maketitle

\begin{abstract}
Language agents are increasingly deployed in complex environments, and every deployment leaves behind trajectories. Rebuilding the environment for post-training, as reinforcement learning requires, is often impractical: it may be proprietary, involve real users, or be too expensive to run again. Environment-free learning, which improves an agent from these trajectories alone, is therefore an important problem. A natural approach is to relabel the trajectories: at every step, a teacher shows what should have been done, and the agent is trained to follow. In context distillation (\cd{}) and on-policy context distillation (\opcd{}), the teacher is the same model conditioned on experience summarized from the trajectories. We find that this recipe works well on some benchmarks but delivers limited gains on others, and we trace the shortfall to the trajectories. The deployed agent that collected them is weak, so few episodes reach the later stages of a task, and the training data hold few steps from them.
For example, on a shopping task, few episodes reach a product page, so the trained agent does not learn what to do there, such as choosing options and placing the order. We call the first stage that few episodes reach the \emph{bottleneck}. We propose \cdup{} (Context Distillation with bottleneck UPsampling), a simple and effective recipe that has an LM agent segment the trajectories into task stages, locates the bottleneck from the share of episodes reaching each stage, and upsamples the steps from it onward at a fixed ratio. On WebShop, \cdup{} improves success over \cd{} by $16.4$ percentage points with \llama{} and $3.1$ with \qwen{}, and on ScienceWorld by $16.9$ and $9.9$. Bottleneck upsampling also raises WebShop success under \opcd{} and with an external expert teacher.
\end{abstract}

\section{Introduction}

Language-model agents are now deployed at scale~\citep{yang2026agentswild}, browsing the web~\citep{hu2025stepdeepresearch,xie2026quest}, writing code~\citep{baumann2026swechat,cursor2026composer2}, operating computers~\citep{yang2026ossymphony,bechard2026terminal}, and controlling robots~\citep{pi2026pi07,wu2026lingbotvla}. Each deployment leaves behind trajectories that come at no extra cost and record where the agent succeeds and fails~\citep{correa2025iterativedeployment}, yet the established recipes for improving an agent return to the environment during training. Reinforcement learning collects fresh rollouts and rewards~\citep{feng2025gigpo,spark2026,wu2026seed}, and trajectory distillation lets a stronger policy interact with the task~\citep{chen2023fireact,zeng2023agenttuning}. Returning to a deployment environment is often impractical~\citep{levine2020offline,chen2026dreamgym}. It may be too large, complex, or proprietary to rebuild~\citep{jain2025r2egym}; its actions may have lasting side effects~\citep{ruan2024toolemu}; and its users cannot be faithfully replayed~\citep{yao2025taubench,zhou2026sim2real}. We therefore study \emph{environment-free learning from trajectories}: given the trajectories a deployed agent has already collected and no further access to the environment, how can the agent improve?

\begin{figure}[t]
\centering
\resizebox{\textwidth}{!}{\input{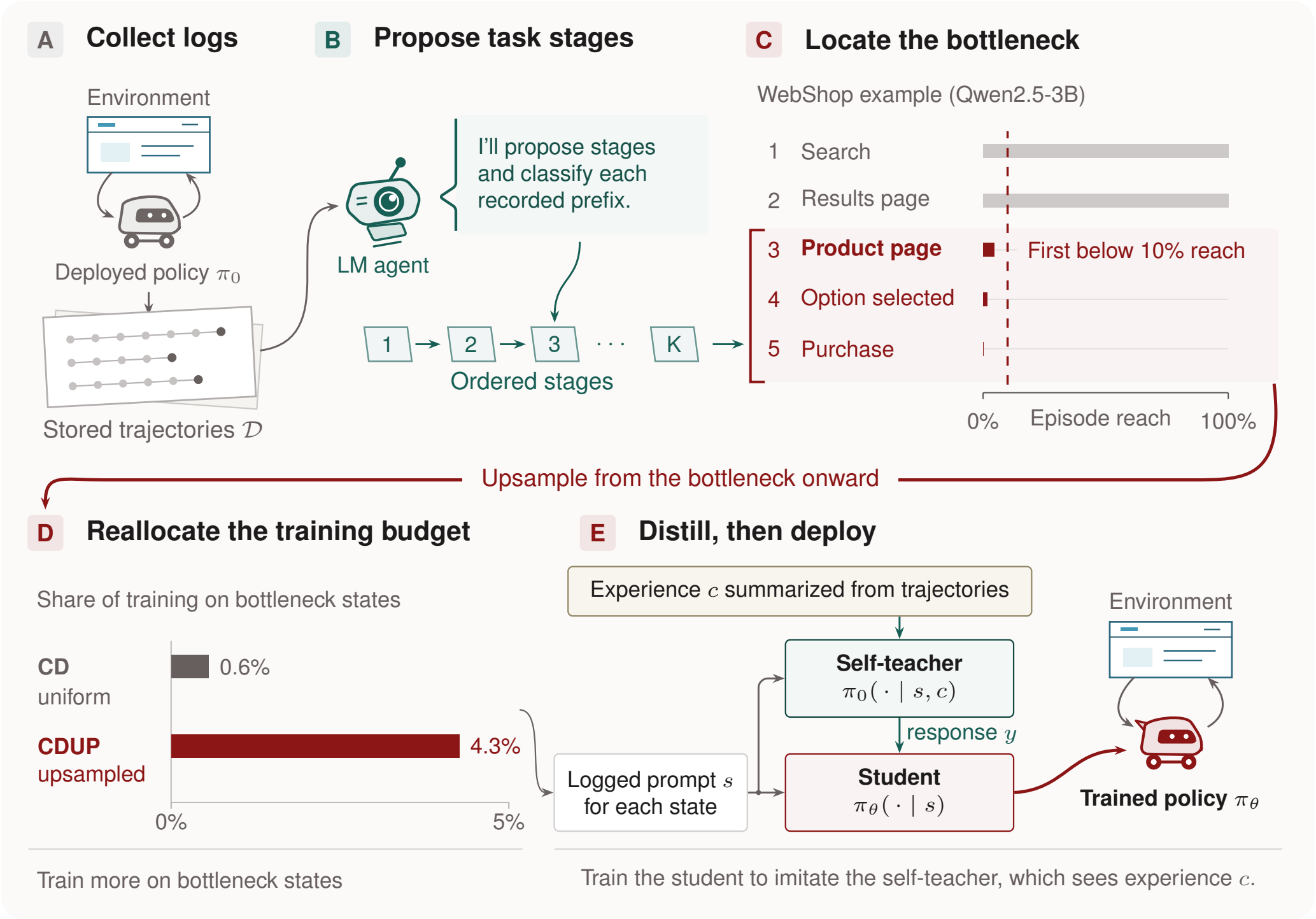}}
\caption{Our proposed method, \cdup{}, from deployment to the trained policy, in order A--E. \textbf{(A)} Collect and store trajectories. \textbf{(B)} An LM agent reads them and proposes ordered task stages, with a classifier in code that assigns each state its stage. \textbf{(C)} Find the \emph{bottleneck}, the first stage that few episodes reach; in WebShop, the product page. \textbf{(D)} Reallocate a fixed training budget toward the bottleneck and every later stage. \textbf{(E)} Distill the self-teacher's responses into a student that sees only the ordinary prompt, then deploy it alone.}
\label{fig:overview}
\end{figure}

Under this setting, the natural way to learn is to relabel the trajectories (Figure~\ref{fig:overview}): at every step of the trajectory, a teacher says what should have been done, and the policy is trained to follow. The question is who the teacher is. A recent line of work takes the teacher from the trajectories themselves, summarizing them into \emph{experience}~\citep{ye2026oel,gou2026sample,opcd2026}. The deployed model conditioned on that experience, the \emph{self-teacher}, teaches a student that sees only the ordinary prompt. The supervised form is context distillation (\cd{})~\citep{snell2022context,gou2026sample}, and the on-policy form, in which the student samples its own responses and the self-teacher scores them, is on-policy context distillation (\opcd{})~\citep{opcd2026,agarwal2024gkd,zhao2026opsd,shenfeld2026sdft}. We analyze where this recipe falls short.

We find that the gains of this recipe are strikingly uneven. On ALFWorld with \qwen{}, \cd{} recovers most of the gain that the experience delivers in context (Table~\ref{tab:gap}); on WebShop it recovers a third, and with \llama{} almost none. The distilled WebShop policies get most of the way to a purchase but rarely complete it.

The trajectories point to a cause of this shortfall (Figure~\ref{fig:overview}C). A weak deployed agent spends most of its steps in the early stages of a task, and few episodes reach the later ones. Uniform training, the standard choice, uses every state equally often, so each stage is trained in proportion to how often it appears in the trajectories. The later decisions, which the deployed agent rarely encountered, receive little exposure even when the self-teacher knows what to do there (Figure~\ref{fig:overview}D). The trained policies indeed reach the stages that the trajectories cover and stop at the first stage the trajectories rarely reach, while their teacher continues (\S\ref{sec:stall}).

We call this stage the \emph{bottleneck}. We propose \cdup{} (Context Distillation with bottleneck UPsampling), a simple and effective recipe that trains more often on the states from the bottleneck onward. \cdup{} has an LM agent segment the trajectories into ordered task stages, locates the bottleneck from the fraction of episodes that reach each stage, and upsamples the states from it onward at a fixed ratio, keeping the total training budget fixed. Bottleneck upsampling adds no data, never touches the environment, and can be used with \cd{}, \opcd{}, or an external teacher.

\cdup{} raises success over \cd{} on both WebShop and ScienceWorld with both models. On WebShop with \llama{} it raises success from $2.3\%$ to $18.8\%$ at the same training budget and optimizer updates; with \qwen{}, success rises from $7.8\%$ to $10.9\%$ and task score from $25.3\%$ to $40.4\%$. On ScienceWorld, success rises from $21.4\%$ to $38.3\%$ and from $15.4\%$ to $25.3\%$, respectively. Matched random-states controls test whether the chosen states account for the gains, and further WebShop experiments apply bottleneck upsampling to \opcd{} and to an external expert.

\paragraph{Contributions.} (i) An empirical study of environment-free learning with \cd{} and \opcd{} on three agent benchmarks, showing that the gains are uneven and tracing the shortfall to the bottleneck (\S\ref{sec:stall}). (ii) Evidence that training more often on the states from the bottleneck onward yields large gains over uniform training at a fixed budget, beyond matched random states, and under \opcd{} and an external teacher (\S\ref{sec:eval}). (iii) \cdup{}, a simple recipe that locates the bottleneck from agent-proposed stages and upsamples the states from it onward at a fixed ratio (\S\ref{sec:cdup}).

\section{Method}
\label{sec:method}

\subsection{Problem setting}

A deployed agent with policy $\pol$ interacts with an environment and leaves behind a set of trajectories $\logD=\{\tau^{(1)},\dots,\tau^{(N)}\}$. Each trajectory $\tau=(s_1,y_1,\dots,s_T,y_T,R)$ records, at every step, the prompt $s_t$ shown to the policy, its response $y_t$, which contains the action, and the episode outcome $R$. We write $s_{it}$ for the state at step $t$ of $\tau^{(i)}$. The state is the serialized prompt, including the task, the recent history, the current observation, and the available actions, and it is exactly what a policy would see if queried there. Learning is environment-free. During training no action can be executed and no new outcome observed, but training may read the trajectories, summarize them, and query a model at any state. At evaluation, the trained policy sees only the ordinary prompt.

\subsection{Self-distillation from experience}

We follow recent work that relabels the trajectories with the deployed model itself~\citep{ye2026oel,gou2026sample,opcd2026}.

\paragraph{Experience and the self-teacher.} Let $\ctx$ denote the \emph{experience}, additional context drawn from $\logD$ such as raw trajectories, summaries, or task-specific guidance. Any procedure that reads the trajectories may produce it, including another model (\S\ref{sec:benchmarks}). The \emph{self-teacher} is the deployed model conditioned on this context alongside the ordinary prompt, $\pol(\cdot\mid s,\ctx)$. Evaluated directly with the experience in its prompt, it is the \emph{in-context teacher}, whose behaviour the student should internalize.

\paragraph{Context distillation (\cd{}).} At each state $s\in\logD$, the self-teacher produces one complete response $y\sim\pol(\cdot\mid s,\ctx)$ containing reasoning and the action, which is never executed; responses that do not project to a valid action are dropped. The student $\student$ is trained on the ordinary prompt to reproduce this \emph{teacher response},
\begin{equation}
\mathcal{L}_{\text{\cd{}}}(\theta)=\mathbb{E}_{s\sim\logD}\big[-\log \student(y\mid s)\big], \qquad y\sim\pol(\cdot\mid s,\ctx).
\label{eq:cd}
\end{equation}

\paragraph{On-policy context distillation (\opcd{}).} \opcd{}~\citep{opcd2026,agarwal2024gkd} replaces the teacher's response with the student's own. At each state, the student samples $y\sim\student(\cdot\mid s)$ from the ordinary prompt, and the frozen self-teacher scores the same tokens under the experience. Each token receives the reward
\begin{equation}
r_k=\log\pol(y_k\mid s,\ctx,y_{<k})-\log\student(y_k\mid s,y_{<k}),
\end{equation}
and the student is trained with the policy-gradient loss
\begin{equation}
\mathcal{L}_{\text{\opcd{}}}(\theta)=-\mathbb{E}_{s\sim\logD,\;y\sim\student(\cdot\mid s)}\Big[\sum_{k}\operatorname{sg}(r_k)\,\log\student(y_k\mid s,y_{<k})\Big],
\label{eq:opcdloss}
\end{equation}
where $\operatorname{sg}$ stops the gradient. Following \citet{lu2025onpolicydistillation}, we use this sampled-token form, which scores only the tokens the student samples. Minimizing it lowers a sampled estimate of the token-level reverse KL divergence $\mathrm{KL}\big(\student(\cdot\mid s)\,\|\,\pol(\cdot\mid s,\ctx)\big)$ from the student to the self-teacher.

\paragraph{Uniform training.} Each state corresponds to one step of a trajectory, so both objectives are step-level losses. We train on model responses, as in agent fine-tuning~\citep{chen2023fireact,zeng2023agenttuning}, and give every retained state the same number of training passes. We call this \emph{uniform training} and use it as the baseline throughout. Bottleneck upsampling (\S\ref{sec:cdup}) changes only these counts.

\subsection{Task stages and the bottleneck}
\label{sec:bottleneck}

\paragraph{Task stages.} Complex tasks are naturally composed of ordered subgoals~\citep{sutton1999options,andreas2017sketches,huang2022zeroshot}, and progress toward success goes through them in turn. We divide each task into $K$ ordered stages following these subgoals. Each state $s_{it}$ receives a stage $z_{it}\in\{1,\ldots,K\}$ from the recorded actions and observations before its action. We obtain the stages from an LM agent that reads the trajectories. Given the recorded trajectories of a family of tasks, it proposes an ordered list of stages and writes a classifier that assigns a stage to a state from the interaction before its action (Appendix~\ref{app:autostages}; the stages of each benchmark are listed in Appendix~\ref{app:stages}).

\paragraph{Episode reach.} Let $M_i$ be the furthest stage reached in $\tau^{(i)}$, including its final action. The \emph{episode reach} of stage $j$ is the fraction of episodes that reach it,
\begin{equation}
\rho_j=\frac{1}{N}\sum_{i=1}^{N}\mathbf{1}[M_i\ge j].
\label{eq:reach}
\end{equation}
An episode counts once regardless of how long it stays in a stage, and reaching a later stage also counts toward the earlier ones. Given a threshold $\eta$, the \emph{bottleneck} is the first stage whose reach falls below $\eta$, and the states at this and subsequent stages are the \emph{bottleneck states},
\begin{equation}
j^\star=\min\{j:\rho_j<\eta\},\qquad
\mathcal{B}=\{s_{it}:z_{it}\ge j^\star\},
\label{eq:bottleneck}
\end{equation}
with $\bar{\mathcal{B}}$ the remaining states.

\subsection{The trained agent stops at the bottleneck}
\label{sec:stall}

\noindent
\begin{minipage}[t]{0.675\textwidth}
\vspace{0pt}
\cd{} comes within two points of the in-context teacher on ALFWorld, but falls $14$ to $38$ points short of it on WebShop and ScienceWorld (Table~\ref{tab:gap}). To see why, we first look at the collected trajectories. On WebShop, a purchase goes through five stages: search, results page, product page, option selected, and purchase (Figure~\ref{fig:overview}C, shown for \qwen{}). Almost every \llama{} deployment episode reaches the results page, but only $33$ of $1{,}440$ open a product page, so the product page is the bottleneck. The training data therefore contain only a few dozen product-page states, and uniform training spends under one percent of training on them. The same pattern holds for \qwen{} and on ScienceWorld (Table~\ref{tab:stages}).
\end{minipage}\hfill
\begin{minipage}[t]{0.295\textwidth}
\vspace{0pt}
\captionof{table}{Success of \cd{} minus the in-context teacher, in points (raw numbers in Table~\ref{tab:main} and App.~\ref{app:alfworld}).}
\label{tab:gap}
\centering
\footnotesize
\setlength{\tabcolsep}{4pt}
\begin{tabular}{@{}lrr@{}}
\toprule
 & Llama & Qwen \\
\midrule
ALFWorld     & $+1.6$  & $-1.7$  \\
WebShop      & $-38.1$ & $-14.1$ \\
ScienceWorld & $-34.9$ & $-30.4$ \\
\bottomrule
\end{tabular}

\end{minipage}
\vspace{12pt}
\begin{figure}[t]
\centering
\includegraphics[width=\textwidth]{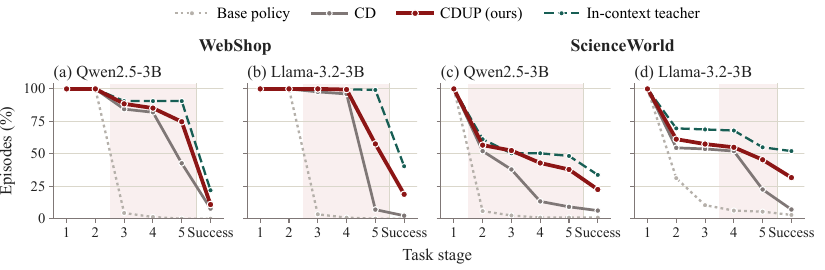}
\caption{How far the evaluated episodes get. Episode reach of each stage (Eq.~\ref{eq:reach}) and exact success over $384$ held-out WebShop episodes and $240$ held-out ScienceWorld find episodes per model. WebShop stages: 1 search, 2 results page, 3 product page, 4 option selected, 5 purchase. ScienceWorld: 1 search, 2 focus, 3 pick up, 4 box's room, 5 move issued. Shaded: the bottleneck stage and those after it. \cdup{} is the method of \S\ref{sec:cdup}. Numbers in Appendix~\ref{app:funnel}.}
\label{fig:funnel}
\end{figure}

We then follow the trained policy through the same stages on held-out tasks (Figure~\ref{fig:funnel}b). The \llama{} policy trained with \cd{} opens a product page in $97.7\%$ of episodes and selects an option in $96.1\%$, but clicks \emph{buy now} in only $7.0\%$. Its in-context teacher buys in $99.2\%$, so the teacher knows what to do on the product page. The student learns to open a product page because that decision is made on results pages, which almost every trajectory contains. Choosing options and buying are decided on product pages, which few trajectories contain. Figure~\ref{fig:funnel} shows the same stop at the bottleneck for \qwen{} and on ScienceWorld, which suggests training more often on the bottleneck states.

\needspace{6\baselineskip}
\subsection{Bottleneck upsampling}
\label{sec:cdup}

Bottleneck upsampling trains more often on the bottleneck states and less often on the others, with the same data and the same number of optimizer updates as uniform training. Combined with \cd{}, it gives \cdup{}, a simple recipe with three steps (Algorithm~\ref{alg:cdup}). First, an LM agent reads the trajectories and proposes ordered task stages with a classifier (\S\ref{sec:bottleneck}). Second, episode reach locates the bottleneck and its states $\mathcal{B}$ (Eq.~\ref{eq:bottleneck}). Third, the student is trained with the \cd{} loss on all states, with the bottleneck states upsampled by a ratio $\ratio$ at a fixed total budget (Eq.~\ref{eq:cdup}).

\begin{algorithm}[!h]
\caption{\cdup{}, context distillation with bottleneck upsampling}
\label{alg:cdup}
\small
\begin{algorithmic}[1]
\Require deployed policy $\pol$, threshold $\eta$, ratio $\ratio$, training passes $V$
\State Deploy $\pol$ in the environment and collect the trajectories $\logD$ \Comment{deployment}
\State Summarize $\logD$ into the experience $\ctx$ \Comment{environment-free update}
\State Let an LM agent read $\logD$ and propose ordered stages with a stage classifier
\State Assign each state $s_{it}$ its stage $z_{it}$ and compute the reach $\rho_j$, the bottleneck $j^\star$, and $\mathcal{B}$ (Eqs.~\ref{eq:reach},~\ref{eq:bottleneck})
\State Sample a teacher response $y\sim\pol(\cdot\mid s,\ctx)$ at every state $s\in\logD$ and drop responses without a valid action
\State Allocate $V_{\mathcal{B}}$ passes to the bottleneck states and $V_{\bar{\mathcal{B}}}$ to the others, at least one per state (Eq.~\ref{eq:alloc})
\State Train $\student$ on the ordinary prompts with $\mathcal{L}_{\text{\cdup{}}}$ (Eq.~\ref{eq:cdup}), training on each state as allocated
\State \Return $\student$, which acts with the ordinary prompt alone \Comment{evaluation}
\end{algorithmic}
\end{algorithm}

\paragraph{Allocation.} Let $V$ be the total number of training passes under uniform training. \cdup{} keeps $V$ fixed, gives the bottleneck states
\begin{equation}
V_{\mathcal{B}}=\min\Big\{\Big\lfloor V\cdot\frac{\ratio|\mathcal{B}|}{\ratio|\mathcal{B}|+|\bar{\mathcal{B}}|}\Big\rceil,\; V-|\bar{\mathcal{B}}|\Big\}, \qquad V_{\bar{\mathcal{B}}}=V-V_{\mathcal{B}},
\label{eq:alloc}
\end{equation}
where $\lfloor\cdot\rceil$ rounds to the nearest integer, and spreads the passes evenly within each group. Each bottleneck state thus receives about $\ratio$ times as many passes as any other state: $\ratio=1$ recovers uniform training, and a larger $\ratio$ moves more of the budget to $\mathcal{B}$. The cap $V-|\bar{\mathcal{B}}|$ keeps at least one pass for every other state and does not bind in our settings. Up to rounding, this allocation realizes the objective
\begin{equation}
\mathcal{L}_{\text{\cdup{}}}(\theta)=\frac{1}{V}\Big[\frac{V_{\mathcal{B}}}{|\mathcal{B}|}\sum_{s\in\mathcal{B}}\ell(s)+\frac{V_{\bar{\mathcal{B}}}}{|\bar{\mathcal{B}}|}\sum_{s\in\bar{\mathcal{B}}}\ell(s)\Big],
\label{eq:cdup}
\end{equation}
where $\ell(s)=-\log\student(y\mid s)$ is the loss of Eq.~\ref{eq:cd} at state $s$. At $\ratio=1$, Eq.~\ref{eq:cdup} reduces to Eq.~\ref{eq:cd}.

\paragraph{Other objectives and teachers.} Because bottleneck upsampling changes only how often each state is used, it applies unchanged to any step-level objective. With \opcd{}, each pass draws a fresh student sample and scores it with the self-teacher: line 5 of Algorithm~\ref{alg:cdup} is omitted and $\ell(s)$ in Eq.~\ref{eq:cdup} becomes the loss of Eq.~\ref{eq:opcdloss} at state $s$. With an external expert in place of the self-teacher, each pass trains on the expert's response (\S\ref{sec:external}).

\section{Experimental Setup}
\label{sec:setup}

\subsection{Models}

We use two open 3B-parameter instruction-tuned models, \qwenfull{}~\citep{qwen25} and \llamafull{}~\citep{llama32modelcard}. Within a benchmark, the same model is the deployed agent that collected the trajectories, the self-teacher that reads the experience, the initialization of the student, and the base policy evaluated without training; only the experience and the task stages come from another model (\S\ref{sec:benchmarks}). Every benchmark is run with both models. \S\ref{sec:external} additionally uses a released WebShop expert, Spark-1.5B~\citep{spark2026}, as an external teacher.

\subsection{Benchmarks}
\label{sec:benchmarks}

For each benchmark we adopt the prompt, agent loop, and decoding of an established agent-training setup: a ReAct-style prompt~\citep{yao2023react}, a history window of five steps, a 30-step limit, and temperature $0.4$. The deployed agent collects its trajectories on the training split, and every policy is evaluated on a disjoint held-out split with the same history window, step limit, and decoding (sizes in Appendix~\ref{app:details}; task stages and bottleneck states in Appendix~\ref{app:stages}).

\paragraph{ALFWorld.} ALFWorld~\citep{shridhar2021alfworld} is a text-based household environment with six task types. Following \citet{wu2026seed}, we report exact success on the seen-validation games. Uniform training already reaches the in-context teacher here (Table~\ref{tab:gap}), so we do not upsample there.

\paragraph{WebShop.} WebShop~\citep{yao2022webshop} asks the agent to find and buy a product that matches a natural-language request. Following \citet{spark2026}, we report exact success and the task score. The reward is given only at the purchase and depends on the product and options chosen along the way. All policies act under the prompt used to train Spark-1.5B (Appendix~\ref{app:prompts}). Appendix~\ref{app:verlprompt} repeats the pipeline under the WebShop prompt of verl-agent~\citep{feng2025gigpo}.

\paragraph{ScienceWorld.} ScienceWorld~\citep{wang2022scienceworld} is a text-based science laboratory. We use seven of its task types (Appendix~\ref{app:details}) and report exact success and progress. A typical task asks the agent to find an object of a given category, pick it up, and move it to a box, often after exploring several rooms.

For each benchmark, the experience contexts are summarized from its training-split trajectories. In practice, the agent being improved is a frontier model, and its developers can analyze its trajectories with a model at least as capable. Our agents are much smaller open models and would analyze their own trajectories less reliably than a frontier model. To keep the analysis as capable as it would be in practice, we delegate it to a stronger model, \ctxmodel{}~\citep{openai2026gpt56}, much as \citet{wu2026seed} use an external trajectory analyzer for their skill generator. The same model, run as an LM agent, segments each benchmark's trajectories into the task stages of \S\ref{sec:bottleneck} (Appendix~\ref{app:autostages}, with other LM agents in Appendix~\ref{app:segmenters}). How best to extract experience is itself an active direction~\citep{shinn2023reflexion,zhao2024expel,suzgun2025cheatsheet,ouyang2026reasoningbank,zhang2026ace,ye2026oel,yeo2026hintsd,wang2026skillsd}. Here we hold the experience fixed and ask how much of it a student can learn, so every method on a benchmark, including the in-context teacher, reads the same contexts. Appendix~\ref{app:contexts} shows the ALFWorld context, and all contexts are released with the code.

\subsection{Training and evaluation}

\cd{} fine-tunes the full model with a learning rate of $10^{-5}$, an effective batch of $64$, and two passes over each state; \cdup{} keeps the same states, teacher responses, total passes, and updates and upsamples the bottleneck states with $\eta=10\%$ and $\ratio=8$ in all four settings; \opcd{} draws one student sample per pass at temperature $1.0$. Appendix~\ref{app:details} gives the allocations and training budgets. Every trained policy is evaluated with the ordinary prompt alone. Differences are tested with paired exact McNemar tests on success and paired sign tests on scores over the shared episodes (Appendix~\ref{app:stats}).

\section{Evaluation}
\label{sec:eval}

\subsection{Main results}

\takeaway{Training more often on the rarely reached later stages of a task improves context distillation on WebShop and ScienceWorld with both models, without new data or a larger training budget.}

\begin{table}[h]
\caption{Main results on WebShop (exact success, mean task score) and ScienceWorld (exact success, mean progress), $384$ held-out episodes per cell, in percent. The in-context teacher reads the experience at inference; every other row uses the ordinary prompt alone. Table~\ref{tab:seeds} reports means and standard deviations over several training seeds. In every table: gray, the teacher acting as a policy; red, our method; bold, the best trained policy.}
\label{tab:main}
\centering
\small
\begin{tabular}{lcccccccc}
\toprule
& \multicolumn{4}{c}{WebShop} & \multicolumn{4}{c}{ScienceWorld} \\
\cmidrule(lr){2-5}\cmidrule(lr){6-9}
& \multicolumn{2}{c}{\llama{}} & \multicolumn{2}{c}{\qwen{}} & \multicolumn{2}{c}{\llama{}} & \multicolumn{2}{c}{\qwen{}} \\
\cmidrule(lr){2-3}\cmidrule(lr){4-5}\cmidrule(lr){6-7}\cmidrule(lr){8-9}
Policy & Success & Score & Success & Score & Success & Progress & Success & Progress \\
\midrule
Base policy & $0.0$ & $0.0$ & $0.0$ & $0.0$ & $9.6$ & $22.1$ & $6.5$ & $26.3$ \\
\rowcolor{refrow}
In-context teacher & $40.4$ & $66.2$ & $21.9$ & $43.0$ & $56.3$ & $66.7$ & $45.8$ & $62.0$ \\
\midrule
\cd{} & $2.3$ & $3.4$ & $7.8$ & $25.3$ & $21.4$ & $53.4$ & $15.4$ & $46.1$ \\
\opcd{} & $2.6$ & $7.9$ & $7.3$ & $34.9$ & $21.1$ & $49.4$ & $18.5$ & $48.6$ \\
\rowcolor{oursrow}
\cdup{} (ours) & $\best{18.8}$ & $\best{37.3}$ & $\best{10.9}$ & $\best{40.4}$ & $\best{38.3}$ & $\best{60.2}$ & $\best{25.3}$ & $\best{52.8}$ \\
\bottomrule
\end{tabular}
\end{table}

Table~\ref{tab:main} reports WebShop and ScienceWorld for both models. \cd{} and \opcd{} improve over the base policies but remain far below the in-context teacher on both, unlike on ALFWorld (Table~\ref{tab:gap}).

\cdup{} closes much of this gap with the same teacher responses, training budget, and updates as \cd{}. It raises ScienceWorld success from $15.4\%$ to $25.3\%$ with \qwen{} and from $21.4\%$ to $38.3\%$ with \llama{}, and WebShop success with \llama{} from $2.3\%$ to $18.8\%$. With \qwen{} on WebShop, the gain appears mainly in task score, from $25.3\%$ to $40.4\%$ (paired tests in Appendix~\ref{app:stats}). Figure~\ref{fig:funnel} shows where the gain comes from. \cdup{} reaches the bottleneck about as often as \cd{} but continues past it: with \llama{} on WebShop, purchase attempts rise from $7.0\%$ to $57.6\%$, and on ScienceWorld the curves continue past each model's bottleneck.

The gains hold across training seeds and with larger models. Averaged over several training seeds, \cdup{} stays above \cd{} and \opcd{} in every setting (Table~\ref{tab:seeds}). With Llama-3.1-8B and Qwen2.5-7B, \cd{} is much stronger, and \cdup{} still improves success over it in all four settings, by $3.6$ to $13.8$ points (Appendix~\ref{app:larger}).

\subsection{Ablations}
\label{sec:ablation}

\takeaway{Emphasizing the bottleneck states is what helps: the same extra training on random states does not. Of the ways we tried, repeating them at a fixed ratio, as in \cdup{}, is the most reliable.}

Each ablation keeps everything of \cdup{} fixed except one aspect of the allocation.

\begin{figure}[t]
\centering
\includegraphics[width=\textwidth]{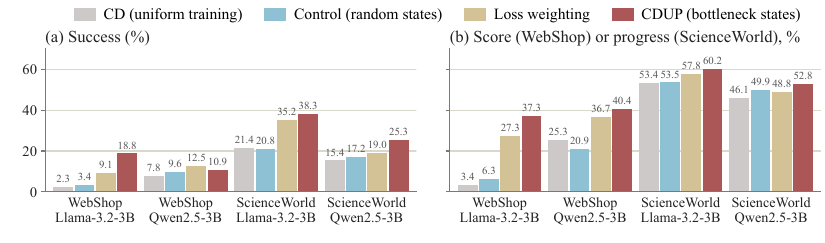}
\caption{Which states are emphasized, and how. The random-states control gives the number of passes each state receives under \cdup{} to an equal number of randomly chosen non-bottleneck states. Loss weighting keeps uniform training and weights the loss of every state so that its total weight matches \cdup{}. Success and score (WebShop) or progress (ScienceWorld) in percent over $384$ held-out episodes; numbers in Appendix~\ref{app:control}.}
\label{fig:control}
\end{figure}

\paragraph{Which states.} \cdup{} both gives extra training to a chosen set of states and makes training uneven across states. The random-states control keeps the second change and removes the first by giving the number of passes each state receives under \cdup{} to an equal number of randomly chosen non-bottleneck states. On all four model--benchmark pairs, it stays within two points of \cd{} in success (Figure~\ref{fig:control}). \cdup{} exceeds the control in success on WebShop with \llama{} and on ScienceWorld with both models, and on WebShop with \qwen{} mainly in task score, $40.4\%$ versus $20.9\%$. Uneven training alone therefore does not help, and the gain requires emphasizing the bottleneck states.

\paragraph{Repetition or loss weighting.} \cdup{} emphasizes the bottleneck states by using them more often. An alternative keeps uniform training and weights the loss of every state by the ratio of its passes under \cdup{} to those under uniform training, so that every state carries the same total weight as under \cdup{}. Loss weighting improves over \cd{} on all four pairs. It is comparable to \cdup{} on ScienceWorld with \llama{} and on WebShop with \qwen{}, and falls clearly behind on the other two pairs (Figure~\ref{fig:control}; Appendix~\ref{app:stats}). Both ways of emphasizing the bottleneck states help, and \cdup{} uses repetition because it was the more reliable of the two in our experiments.

\paragraph{Balanced sampling.} \cdup{} needs a threshold and a ratio (Appendix~\ref{app:ratio} varies both). Balanced sampling, the simplest rule we considered when designing \cdup{}, needs neither: it gives every task stage the same share of training, keeps every state, and leaves the total number of passes unchanged. On ScienceWorld it performs about as well as \cdup{} with both models, and on WebShop it is clearly worse with both (Appendix~\ref{app:balanced}). An equal share ignores how many states a stage holds, so the states of a rarely reached stage are used many times more often than under \cdup{}, and the other stages either lose training they need or the same few examples are repeated too often. Together, these ablations show that the bottleneck states shape what the trained agent learns and that emphasizing them helps. How best to emphasize them remains open; \cdup{} is one effective choice.

\subsection{Bottleneck upsampling beyond context distillation}
\label{sec:external}

\takeaway{Bottleneck upsampling also helps with on-policy context distillation and with an external expert teacher, so it is not tied to one training method.}

\vspace{-6pt}
\begin{table}[!h]
\caption{Bottleneck upsampling beyond context distillation, WebShop, $384$ episodes per policy; cells give success / task score in percent. (a) \llama{} with its self-teacher, changing only how passes are allocated within each objective. (b) Spark-1.5B relabels the \qwen{} deployed agent's states or supplies its own trajectories. Upsampling uses the bottleneck states at $\ratio=8$ and the random-states control of Figure~\ref{fig:control}.}
\label{tab:external}
\centering
\footnotesize
\setlength{\tabcolsep}{3.5pt}
\begin{minipage}[t]{0.44\textwidth}
\centering
(a) Objective swap (\llama{} self-teacher)\\[3pt]
\begin{tabular}{lcc}
\toprule
Objective & Uniform & Upsampled \\
\midrule
\cd{} & $2.3/3.4$ & $18.8/37.3$ \\
\opcd{} & $2.6/7.9$ & $6.5/20.0$ \\
\bottomrule
\end{tabular}
\end{minipage}\hfill
\begin{minipage}[t]{0.54\textwidth}
\centering
(b) External teacher: Spark-1.5B, \qwen{} student\\[3pt]
\begin{tabular}{lc}
\toprule
Student training data & Success / score \\
\midrule
\rowcolor{refrow}
Teacher model (Spark-1.5B) & $58.6/70.4$ \\
Teacher trajectories & $44.8/66.0$ \\
Teacher responses on deployed states & $2.1/13.9$ \\
\rowcolor{oursrow}
\quad + bottleneck upsampling & $20.6/33.3$ \\
\quad + random-states control & $1.8/13.5$ \\
\bottomrule
\end{tabular}
\end{minipage}
\end{table}

Table~\ref{tab:external} combines bottleneck upsampling with another objective and another teacher on WebShop.

\paragraph{Objective.} Panel (a) replaces \cd{} with \opcd{}, where each pass draws a fresh student sample and scores it with the frozen self-teacher. With \llama{}, upsampling raises \opcd{}'s success from $2.6\%$ to $6.5\%$ and its task score from $7.9\%$ to $20.0\%$. Both allocations share each objective's training budget (Appendix~\ref{app:details}).

\paragraph{Teacher.} Panel (b) replaces the self-teacher with an external expert, Spark-1.5B, a released WebShop policy, and trains each student with plain SFT. Fine-tuning on the expert's own trajectories recovers most of its success, but relabelling the deployed agent's states with the expert recovers almost none. The bottleneck is the same stage as with the self-teacher. Only $50$ of the $16{,}032$ teacher responses lie at or after it, and uniform training gives them $100$ of $32{,}064$ passes. Upsampling them at $\ratio=8$ raises this to $783$ passes and success from $2.1\%$ to $20.6\%$ at the same total number of passes, while the random-states control stays at $1.8\%$.

\section{Related Work}

\paragraph{Agent post-training.} Post-training of language-model agents takes three main forms. Reinforcement learning has the agent interact with the environment repeatedly and updates it from the rewards it receives~\citep{feng2025gigpo,spark2026,wu2026seed,wang2025ragen,xi2025agentgymrl,zhang2026agenticrlsurvey}. Supervised fine-tuning most often uses trajectories that a teacher model produced by acting in the environment~\citep{chen2023fireact,zeng2023agenttuning,prabhakar2025apigenmt,pan2025swegym,raoof2026openthoughts,lu2026agentannotators}, and several methods combine the two by mixing such trajectories into reinforcement learning~\citep{yan2025luffy,zhang2025chord}. On-policy distillation has the student generate its own outputs and a teacher model score their tokens~\citep{lin2020imitkd,agarwal2024gkd,gu2024minillm,qwen3}, and for agents the student generates them by acting in the environment~\citep{li2026guidedopd,wu2026seed,zhong2026sod,zhou2026sageopd,tan2026atod}. All three collect new trajectories in the environment.

\paragraph{Context distillation.} A language model performs better when its prompt contains useful information, such as task instructions, hints, or demonstrations. Context distillation trains the model to behave without this information as it does with it. The model conditioned on the context generates responses, and the same model is fine-tuned to produce them from the prompt alone~\citep{askell2021general,snell2022context,padmanabhan2023propagating,bhargava2024promptbaking,shin2025genpi}. This is closely related to privileged information distillation, where the teacher sees information that is available only during training~\citep{lopezpaz2016unifying,penaloza2026pid,chakraborty2026pedagogicalrl}. For agents the context holds experience from earlier interactions, given as hints~\citep{yeo2026hintsd}, skills~\citep{wang2026skillsd,wu2026seed,lu2026sdar,pan2026bcsd}, or a summary of the agent's own trajectories~\citep{gou2026sample,ye2026oel,chen2026experienceinternalization}. In on-policy context distillation the student generates the response and the context-conditioned model scores its tokens~\citep{opcd2026,zhao2026opsd,shenfeld2026sdft,wang2026contextreturns,kaur2026opsdthinking}. These methods differ in what the context contains and in how the teacher's behaviour is transferred. We use both objectives and study which states to train them on.

\paragraph{Environment-free learning from trajectories.} In our setting the agent must improve from trajectories collected earlier, with no further interaction. Offline reinforcement learning uses the rewards of the recorded actions~\citep{levine2020offline,snell2023ilql,hong2024qsft,bai2024digirl,hu2025glider}, and concurrent work builds self-supervised tasks from the trajectories~\citep{mendes2026solo}. A teacher can also supervise the recorded states, either by saying what should have been done there or by scoring the policy's own responses. The teacher can be an external expert~\citep{liao2026reopd,diao2026sapd} or the deployed model itself conditioned on experience from the trajectories~\citep{gou2026sample,ye2026oel}. Our main experiments use the second kind of teacher, and \S\ref{sec:external} uses an external expert.

\paragraph{State coverage.} Imitation on a fixed set of states is limited by which states the set contains~\citep{ross2011dagger}. \textsc{DAgger} addresses this with further environment interaction. It runs the current learner in the environment, has the expert label the states the learner visits, and adds these states to the training set. Recent work applies this loop to language-model agents~\citep{choudhury2025leap,daggerllm2026,ye2026fewteachersteps,lauffer2025oec,lyu2026score}. Without the environment no new states can be observed; we hold the recorded states fixed and study how often each is used. \cdup{} sets these counts by task stage, using the states from the bottleneck onward more often.

\needspace{10\baselineskip}
\section{Conclusion}

Deployed agents accumulate trajectories in environments that are often impractical to rebuild for training, which calls for environment-free learning. Context distillation learns from these trajectories with the deployed model as the teacher, but its gains are uneven. We trace the shortfall to the trajectories: the deployed agent rarely reaches the later stages of a task, so the trained agent does not learn what to do there. \cdup{} locates the first stage that few episodes reach and trains more often on the states from it onward. At the same data and training budget, it raises success on WebShop and ScienceWorld with two model families, and the same upsampling also helps with other objectives and teachers. How much an agent learns from its trajectories depends on which states training emphasizes.

\subsection*{AI use statement}

In this work, we used generative AI tools to implement methods and to run
experiments and analyses, in the form of a coding assistant that wrote and
revised code under our direction. We have not used generative AI tools to
develop theoretical models or conceptual frameworks, to formulate or prove
mathematical claims, or to generate synthetic datasets, and the remaining
tasks with required disclosure are not applicable to this work. Additionally,
we used generative AI tools to improve the readability of the paper and to
identify related literature. A language model is also a component of the
method itself, as described in Section~\ref{sec:benchmarks} and
Appendix~\ref{app:autostages}. We have reviewed all AI-assisted work. The code
was reviewed by the authors, every reported number was verified against the
stored run artifacts, and every suggested reference was checked before
citation. We take responsibility for the final content of this work,
including text, claims or artifacts produced with the aid of generative AI.

\subsubsection*{Acknowledgments}
This research is partially funded by the National Science Foundation under CAREER Award No. 2541536, the NVIDIA Academic Grant, the Amazon Research Award, and the Ministry of Education, Singapore, under the Academic Research Fund Tier 1 (FY2025) (Grant~T1~251RES2507). We thank Lambda for compute credits provided through the Lambda Research Grant Program, and the anonymous reviewers for their constructive feedback.

\bibliography{references}

\begin{thebibliography}{87}
\providecommand{\natexlab}[1]{#1}
\providecommand{\url}[1]{\texttt{#1}}
\expandafter\ifx\csname urlstyle\endcsname\relax
  \providecommand{\doi}[1]{doi: #1}\else
  \providecommand{\doi}{doi: \begingroup \urlstyle{rm}\Url}\fi

\bibitem[Agarwal et~al.(2024)Agarwal, Vieillard, Zhou, Stanczyk, Ramos~Garea,
  Geist, and Bachem]{agarwal2024gkd}
Rishabh Agarwal, Nino Vieillard, Yongchao Zhou, Piotr Stanczyk, Sabela
  Ramos~Garea, Matthieu Geist, and Olivier Bachem.
\newblock On-policy distillation of language models: Learning from
  self-generated mistakes.
\newblock In B.~Kim, Y.~Yue, S.~Chaudhuri, K.~Fragkiadaki, M.~Khan, and Y.~Sun
  (eds.), \emph{International Conference on Learning Representations}, volume
  2024, pp.\  21246--21263, 2024.
\newblock URL
  \url{https://proceedings.iclr.cc/paper_files/paper/2024/file/5be69a584901a26c521c2b51e40a4c20-Paper-Conference.pdf}.

\bibitem[Andreas et~al.(2017)Andreas, Klein, and Levine]{andreas2017sketches}
Jacob Andreas, Dan Klein, and Sergey Levine.
\newblock Modular multitask reinforcement learning with policy sketches.
\newblock In Doina Precup and Yee~Whye Teh (eds.), \emph{Proceedings of the
  34th International Conference on Machine Learning}, volume~70 of
  \emph{Proceedings of Machine Learning Research}, pp.\  166--175. PMLR, 06--11
  Aug 2017.
\newblock URL \url{https://proceedings.mlr.press/v70/andreas17a.html}.

\bibitem[Askell et~al.(2021)Askell, Bai, Chen, Drain, Ganguli, Henighan, Jones,
  Joseph, Mann, DasSarma, Elhage, Hatfield-Dodds, Hernandez, Kernion, Ndousse,
  Olsson, Amodei, Brown, Clark, McCandlish, Olah, and
  Kaplan]{askell2021general}
Amanda Askell, Yuntao Bai, Anna Chen, Dawn Drain, Deep Ganguli, Tom Henighan,
  Andy Jones, Nicholas Joseph, Ben Mann, Nova DasSarma, Nelson Elhage, Zac
  Hatfield-Dodds, Danny Hernandez, Jackson Kernion, Kamal Ndousse, Catherine
  Olsson, Dario Amodei, Tom Brown, Jack Clark, Sam McCandlish, Chris Olah, and
  Jared Kaplan.
\newblock A general language assistant as a laboratory for alignment, 2021.
\newblock URL \url{https://arxiv.org/abs/2112.00861}.

\bibitem[Bai et~al.(2024)Bai, Zhou, Cemri, Pan, Suhr, Levine, and
  Kumar]{bai2024digirl}
Hao Bai, Yifei Zhou, Mert Cemri, Jiayi Pan, Alane Suhr, Sergey Levine, and
  Aviral Kumar.
\newblock {DigiRL}: Training in-the-wild device-control agents with autonomous
  reinforcement learning.
\newblock In A.~Globerson, L.~Mackey, D.~Belgrave, A.~Fan, U.~Paquet,
  J.~Tomczak, and C.~Zhang (eds.), \emph{Advances in Neural Information
  Processing Systems}, volume~37, pp.\  12461--12495. Curran Associates, Inc.,
  2024.
\newblock \doi{10.52202/079017-0397}.
\newblock URL
  \url{https://proceedings.neurips.cc/paper_files/paper/2024/file/1704ddd0bb89f159dfe609b32c889995-Paper-Conference.pdf}.

\bibitem[Baumann et~al.(2026)Baumann, Padmakumar, Li, Yang, Yang, and
  Koyejo]{baumann2026swechat}
Joachim Baumann, Vishakh Padmakumar, Xiang Li, John Yang, Diyi Yang, and Sanmi
  Koyejo.
\newblock {SWE}-chat: Coding agent interactions from real users in the wild.
\newblock In \emph{Third Conference on Language Modeling}, 2026.
\newblock URL \url{https://openreview.net/forum?id=KMAxjswrFe}.

\bibitem[Bechard et~al.(2026)Bechard, Ayala, Chen, Skelton, Davasam, Sunkara,
  Yadav, and Rajeswar]{bechard2026terminal}
Patrice Bechard, Orlando~Marquez Ayala, Emily Chen, Jordan Skelton, Sagar
  Davasam, Srinivas Sunkara, Vikas Yadav, and Sai Rajeswar.
\newblock Terminal agents suffice for enterprise automation.
\newblock \emph{Transactions on Machine Learning Research}, 2026.
\newblock URL \url{https://arxiv.org/abs/2604.00073}.

\bibitem[Bhargava et~al.(2024)Bhargava, Witkowski, Detkov, and
  Thomson]{bhargava2024promptbaking}
Aman Bhargava, Cameron Witkowski, Alexander Detkov, and Matt Thomson.
\newblock Prompt baking, 2024.
\newblock URL \url{https://arxiv.org/abs/2409.13697}.

\bibitem[Chakraborty et~al.(2026)Chakraborty, Ziems, Huang, Jiang, Bedi, and
  Khattab]{chakraborty2026pedagogicalrl}
Souradip Chakraborty, Noah Ziems, Furong Huang, Meng Jiang, Amrit~Singh Bedi,
  and Omar Khattab.
\newblock Pedagogical {RL}: Teaching models to teach themselves with privileged
  information, 2026.
\newblock URL \url{https://noahziems.com/pedagogical-rl}.

\bibitem[Chen et~al.(2023)Chen, Shu, Shareghi, Collier, Narasimhan, and
  Yao]{chen2023fireact}
Baian Chen, Chang Shu, Ehsan Shareghi, Nigel Collier, Karthik Narasimhan, and
  Shunyu Yao.
\newblock {FireAct}: Toward language agent fine-tuning, 2023.
\newblock URL \url{https://arxiv.org/abs/2310.05915}.

\bibitem[Chen et~al.(2026{\natexlab{a}})Chen, Yang, Fan, Nie, Sun, Zheng, Hu,
  Pan, Zeng, and Lin]{chen2026experienceinternalization}
Jingwen Chen, Wenkai Yang, Shengda Fan, Wenbo Nie, Chenxing Sun, Shaodong
  Zheng, Yangen Hu, Lu~Pan, Ke~Zeng, and Yankai Lin.
\newblock Rethinking continual experience internalization for self-evolving
  {LLM} agents, 2026{\natexlab{a}}.
\newblock URL \url{https://arxiv.org/abs/2606.04703}.

\bibitem[Chen et~al.(2026{\natexlab{b}})Chen, Zhao, Zhang, Liu, Qi, Wu,
  Kalluri, Cao, Xiong, Tong, Yao, Li, Zhu, Li, Song, Li, Weston, and
  Huynh]{chen2026dreamgym}
Zhaorun Chen, Zhuokai Zhao, Kai Zhang, Bo~Liu, Qi~Qi, Yifan Wu, Tarun Kalluri,
  Xuefei Cao, Yuanhao Xiong, Haibo Tong, Huaxiu Yao, Hengduo Li, Jiacheng Zhu,
  Xian Li, Dawn Song, Bo~Li, Jason~E Weston, and Dat Huynh.
\newblock Scaling agent learning via experience synthesis.
\newblock In C.~Vondrick, B.~Hariharan, C.~Raffel, L.~Pinto, D.~Yang, and
  A.~Faust (eds.), \emph{International Conference on Learning Representations},
  volume 2026, pp.\  121394--121420, 2026{\natexlab{b}}.
\newblock URL
  \url{https://proceedings.iclr.cc/paper_files/paper/2026/file/c53793534833d30a40f3d18352735519-Paper-Conference.pdf}.

\bibitem[Choudhury \& Sodhi(2025)Choudhury and Sodhi]{choudhury2025leap}
Sanjiban Choudhury and Paloma Sodhi.
\newblock Better than your teacher: {LLM} agents that learn from privileged
  {AI} feedback.
\newblock In \emph{The Thirteenth International Conference on Learning
  Representations}, 2025.
\newblock URL \url{https://arxiv.org/abs/2410.05434}.

\bibitem[Corr{\^e}a et~al.(2025)Corr{\^e}a, Gelberg, Melo, Shumailov, Pereira,
  and Gal]{correa2025iterativedeployment}
Augusto~B. Corr{\^e}a, Yoav Gelberg, Luckeciano~C. Melo, Ilia Shumailov,
  Andr{\'e}~G. Pereira, and Yarin Gal.
\newblock Iterative deployment improves planning skills in {LLMs}, 2025.
\newblock URL \url{https://arxiv.org/abs/2512.24940}.

\bibitem[{Cursor Research} et~al.(2026){Cursor Research}, Chan, Shalaby,
  Wettig, Sanger, Zhai, Ajay, Nair, Snell, Lu, Shen, Jia, Cassano, Liu, Chen,
  Wildermuth, Jackson, Li, Katz, Yao, Hejna, Warner, Vering, Frans, Danilek,
  Wright, Cen, Melas-Kyriazi, Truell, de~Jong, Jain, Schmidt, Wang,
  Muennighoff, Rybkin, Loh, Kravtsov, Yadav, Shah, Kottler, Rush, Zhang, Jain,
  Sankar, Heule, Sul, Asif, Rong, Zhu, Lin, Wu, Volkov, Zemlyanskiy, Holbrook,
  and Zhang]{cursor2026composer2}
{Cursor Research}, Aaron Chan, Ahmed Shalaby, Alexander Wettig, Aman Sanger,
  Andrew Zhai, Anurag Ajay, Ashvin Nair, Charlie Snell, Chen Lu, Chen Shen,
  Emily Jia, Federico Cassano, Hanpeng Liu, Haoyu Chen, Henry Wildermuth, Jacob
  Jackson, Janet Li, Jediah Katz, Jiajun Yao, Joey Hejna, Josh Warner, Julius
  Vering, Kevin Frans, Lee Danilek, Less Wright, Lujing Cen, Luke
  Melas-Kyriazi, Michael Truell, Michiel de~Jong, Naman Jain, Nate Schmidt,
  Nathan Wang, Niklas Muennighoff, Oleg Rybkin, Paul Loh, Phillip Kravtsov,
  Rishabh Yadav, Sahil Shah, Sam Kottler, Alexander~M Rush, Shengtong Zhang,
  Shomil Jain, Sriram Sankar, Stefan Heule, Stuart~H. Sul, Sualeh Asif, Victor
  Rong, Wanqi Zhu, William Lin, Yuchen Wu, Yuri Volkov, Yury Zemlyanskiy, Zack
  Holbrook, and Zhiyuan Zhang.
\newblock Composer 2 technical report, 2026.
\newblock URL \url{https://arxiv.org/abs/2603.24477}.

\bibitem[Diao et~al.(2026)Diao, Wang, Shi, Ding, Li, Weng, and
  Cai]{diao2026sapd}
Juncheng Diao, Haibin Wang, Wei Shi, Yifan Ding, Qingbin Li, Rongxiang Weng,
  and Xunliang Cai.
\newblock {SAPD}: Learning from agent experience without environment
  interaction, 2026.
\newblock URL \url{https://arxiv.org/abs/2610.27847}.

\bibitem[Feng et~al.(2025)Feng, Xue, Liu, and An]{feng2025gigpo}
Lang Feng, Zhenghai Xue, Tingcong Liu, and Bo~An.
\newblock Group-in-group policy optimization for {LLM} agent training.
\newblock In D.~Belgrave, C.~Zhang, H.~Lin, R.~Pascanu, P.~Koniusz,
  M.~Ghassemi, and N.~Chen (eds.), \emph{Advances in Neural Information
  Processing Systems}, volume 38, Main Conference, pp.\  46375--46408. Curran
  Associates, Inc., 2025.
\newblock \doi{10.52202/085713-1544}.
\newblock URL
  \url{https://proceedings.neurips.cc/paper_files/paper/2025/file/420c9f777c0b4f78d515e53cf74d58b2-Paper-Conference.pdf}.

\bibitem[Gou et~al.(2026)Gou, Tu, Fang, Cai, and Rezatofighi]{gou2026sample}
Chenhui Gou, Haoqin Tu, Yunhao Fang, Jianfei Cai, and Hamid Rezatofighi.
\newblock Sample-efficient learning from agent experience, 2026.
\newblock URL \url{https://arxiv.org/abs/2607.21051}.

\bibitem[Gu et~al.(2024)Gu, Dong, Wei, and Huang]{gu2024minillm}
Yuxian Gu, Li~Dong, Furu Wei, and Minlie Huang.
\newblock {MiniLLM}: Knowledge distillation of large language models.
\newblock In B.~Kim, Y.~Yue, S.~Chaudhuri, K.~Fragkiadaki, M.~Khan, and Y.~Sun
  (eds.), \emph{International Conference on Learning Representations}, volume
  2024, pp.\  32694--32717, 2024.
\newblock URL
  \url{https://proceedings.iclr.cc/paper_files/paper/2024/file/8ac015d409635f196f9e3e9dcfb9a94e-Paper-Conference.pdf}.

\bibitem[Hong et~al.(2025)Hong, Dragan, and Levine]{hong2024qsft}
Joey Hong, Anca Dragan, and Sergey Levine.
\newblock {Q-SFT}: {Q}-learning for language models via supervised fine-tuning.
\newblock In Y.~Yue, A.~Garg, N.~Peng, F.~Sha, and R.~Yu (eds.),
  \emph{International Conference on Learning Representations}, volume 2025,
  pp.\  67723--67739, 2025.
\newblock URL
  \url{https://proceedings.iclr.cc/paper_files/paper/2025/file/a9531a3e64e6167c7e1e671157082682-Paper-Conference.pdf}.

\bibitem[Hu et~al.(2025{\natexlab{a}})Hu, Du, Wang, Lin, Chen, Liu, Miao, Yue,
  You, Ji, Yuan, Deng, Yuan, Zhang, Liu, Liu, Xu, Cao, Zhang, Wang, Shu, Zhang,
  Zhang, Gong, Chang, Li, Ma, Jia, Wang, Liu, Bai, Liu, Liu, Wang, Wu, Du, Li,
  Sun, Gong, Chen, Zhao, Lin, Ren, Wang, Zhang, Li, Ma, An, Xie, Li, Li, Yang,
  Chen, Liu, Luo, Song, Ding, Liang, Li, Zhang, Zhang, Jiao, Jiang, Chen, Li,
  Zhang, and Zhu]{hu2025stepdeepresearch}
Chen Hu, Haikuo Du, Heng Wang, Lin Lin, Mingrui Chen, Peng Liu, Ruihang Miao,
  Tianchi Yue, Wang You, Wei Ji, Wei Yuan, Wenjin Deng, Xiaojian Yuan, Xiaoyun
  Zhang, Xiangyu Liu, Xikai Liu, Yanming Xu, Yicheng Cao, Yifei Zhang, Yongyao
  Wang, Yubo Shu, Yurong Zhang, Yuxiang Zhang, Zheng Gong, Zhichao Chang,
  Binyan Li, Dan Ma, Furong Jia, Hongyuan Wang, Jiayu Liu, Jing Bai, Junlan
  Liu, Manjiao Liu, Na~Wang, Qiuping Wu, Qinxin Du, Shiwei Li, Wen Sun, Yifeng
  Gong, Yonglin Chen, Yuling Zhao, Yuxuan Lin, Ziqi Ren, Zixuan Wang, Aihu
  Zhang, Brian Li, Buyun Ma, Kang An, Li~Xie, Mingliang Li, Pan Li, Shidong
  Yang, Xi~Chen, Xiaojia Liu, Yuchu Luo, Yuan Song, YuanHao Ding, Yuanwei
  Liang, Zexi Li, Zhaoning Zhang, Zixin Zhang, Binxing Jiao, Daxin Jiang,
  Jiansheng Chen, Jing Li, Xiangyu Zhang, and Yibo Zhu.
\newblock {Step-DeepResearch} technical report, 2025{\natexlab{a}}.
\newblock URL \url{https://arxiv.org/abs/2512.20491}.

\bibitem[Hu et~al.(2025{\natexlab{b}})Hu, Liu, Qu, Yue, Chen, Wang, and
  Cheng]{hu2025glider}
Zican Hu, Wei Liu, Xiaoye Qu, Xiangyu Yue, Chunlin Chen, Zhi Wang, and
  Yu~Cheng.
\newblock Divide and conquer: Grounding {LLM}s as efficient decision-making
  agents via offline hierarchical reinforcement learning.
\newblock In Aarti Singh, Maryam Fazel, Daniel Hsu, Simon Lacoste-Julien, Felix
  Berkenkamp, Tegan Maharaj, Kiri Wagstaff, and Jerry Zhu (eds.),
  \emph{Proceedings of the 42nd International Conference on Machine Learning},
  volume 267 of \emph{Proceedings of Machine Learning Research}, pp.\
  24570--24590. PMLR, 13--19 Jul 2025{\natexlab{b}}.
\newblock URL \url{https://proceedings.mlr.press/v267/hu25q.html}.

\bibitem[Huang et~al.(2022)Huang, Abbeel, Pathak, and
  Mordatch]{huang2022zeroshot}
Wenlong Huang, Pieter Abbeel, Deepak Pathak, and Igor Mordatch.
\newblock Language models as zero-shot planners: Extracting actionable
  knowledge for embodied agents.
\newblock In Kamalika Chaudhuri, Stefanie Jegelka, Le~Song, Csaba Szepesvari,
  Gang Niu, and Sivan Sabato (eds.), \emph{Proceedings of the 39th
  International Conference on Machine Learning}, volume 162 of
  \emph{Proceedings of Machine Learning Research}, pp.\  9118--9147. PMLR,
  17--23 Jul 2022.
\newblock URL \url{https://proceedings.mlr.press/v162/huang22a.html}.

\bibitem[Jain et~al.(2025)Jain, Singh, Shetty, Zhang, Zheng, Sen, and
  Stoica]{jain2025r2egym}
Naman Jain, Jaskirat Singh, Manish Shetty, Tianjun Zhang, Liang Zheng, Koushik
  Sen, and Ion Stoica.
\newblock {R2E}-gym: Procedural environment generation and hybrid verifiers for
  scaling open-weights {SWE} agents.
\newblock In \emph{Second Conference on Language Modeling}, 2025.
\newblock URL \url{https://openreview.net/forum?id=7evvwwdo3z}.

\bibitem[Kaur et~al.(2026)Kaur, Ri, He, Fowl, and Arora]{kaur2026opsdthinking}
Simran Kaur, Narutatsu Ri, Yinghui He, Liam Fowl, and Sanjeev Arora.
\newblock Rethinking on-policy self-distillation for thinking models.
\newblock In \emph{Advances in Neural Information Processing Systems}, 2026.
\newblock URL \url{https://arxiv.org/abs/2607.05184}.

\bibitem[Lauffer et~al.(2026)Lauffer, Deng, Kundurthy, Kenstler, and
  Da]{lauffer2025oec}
Niklas Lauffer, Xiang Deng, Srivatsa~R Kundurthy, Brad Kenstler, and Jeff Da.
\newblock Imitation learning for multi-turn {LM} agents via on-policy expert
  corrections.
\newblock In \emph{Forty-third International Conference on Machine Learning},
  2026.
\newblock URL \url{https://openreview.net/forum?id=l0LA4SUA50}.

\bibitem[Levine et~al.(2020)Levine, Kumar, Tucker, and Fu]{levine2020offline}
Sergey Levine, Aviral Kumar, George Tucker, and Justin Fu.
\newblock Offline reinforcement learning: Tutorial, review, and perspectives on
  open problems, 2020.
\newblock URL \url{https://arxiv.org/abs/2005.01643}.

\bibitem[Li et~al.(2026{\natexlab{a}})Li, Qiang, Huang, Gao, Zhang, He, and
  Dai]{daggerllm2026}
Changhao Li, Rushi Qiang, Jiawei Huang, Chenxiao Gao, Chao Zhang, Niao He, and
  Bo~Dai.
\newblock Revisiting {DAgger} in the era of {LLM}-agents, 2026{\natexlab{a}}.
\newblock URL \url{https://arxiv.org/abs/2605.12913}.

\bibitem[Li et~al.(2026{\natexlab{b}})Li, Zheng, Song, Liu, Yang, Sun, Zhong,
  Zhang, Guo, Fang, and Wang]{li2026guidedopd}
Gengsheng Li, Mao Zheng, Mingyang Song, Ruiqi Liu, Tianyu Yang, Jie Sun, Qiyong
  Zhong, Dan Zhang, Haiyun Guo, Junfeng Fang, and Jinqiao Wang.
\newblock On-policy distillation with curriculum turn-level guidance for
  multi-turn agents.
\newblock In \emph{Proceedings of the 2026 Conference on Empirical Methods in
  Natural Language Processing}, pp.\  32539--32555, 2026{\natexlab{b}}.
\newblock URL \url{https://aclanthology.org/2026.emnlp-main.1424/}.

\bibitem[Liao et~al.(2026)Liao, Dong, Monz, Xu, Dong, and Wei]{liao2026reopd}
Baohao Liao, Hanze Dong, Christof Monz, Xinxing Xu, Li~Dong, and Furu Wei.
\newblock Multi-turn on-policy distillation with prefix replay, 2026.
\newblock URL \url{https://arxiv.org/abs/2607.04763}.

\bibitem[Lin et~al.(2020)Lin, Wohlwend, Chen, and Lei]{lin2020imitkd}
Alexander Lin, Jeremy Wohlwend, Howard Chen, and Tao Lei.
\newblock Autoregressive knowledge distillation through imitation learning.
\newblock In Bonnie Webber, Trevor Cohn, Yulan He, and Yang Liu (eds.),
  \emph{Proceedings of the 2020 Conference on Empirical Methods in Natural
  Language Processing (EMNLP)}, pp.\  6121--6133, Online, November 2020.
  Association for Computational Linguistics.
\newblock \doi{10.18653/v1/2020.emnlp-main.494}.
\newblock URL \url{https://aclanthology.org/2020.emnlp-main.494/}.

\bibitem[Lopez-Paz et~al.(2016)Lopez-Paz, Bottou, Sch{\"o}lkopf, and
  Vapnik]{lopezpaz2016unifying}
David Lopez-Paz, L{\'e}on Bottou, Bernhard Sch{\"o}lkopf, and Vladimir Vapnik.
\newblock Unifying distillation and privileged information.
\newblock In \emph{International Conference on Learning Representations}, 2016.
\newblock URL \url{https://arxiv.org/abs/1511.03643}.

\bibitem[Lu \& {Thinking Machines Lab}(2025)Lu and {Thinking Machines
  Lab}]{lu2025onpolicydistillation}
Kevin Lu and {Thinking Machines Lab}.
\newblock On-policy distillation.
\newblock \emph{Thinking Machines Lab: Connectionism}, 2025.
\newblock \doi{10.64434/tml.20251026}.
\newblock https://thinkingmachines.ai/blog/on-policy-distillation.

\bibitem[L{\`u} \& Reddy(2026)L{\`u} and Reddy]{lu2026agentannotators}
Xing~Han L{\`u} and Siva Reddy.
\newblock Structured distillation of web agent capabilities enables
  generalization, 2026.
\newblock URL \url{https://arxiv.org/abs/2604.07776}.

\bibitem[Lu et~al.(2026)Lu, Yao, Han, Wang, Wu, Gu, Cai, Lu, Xiao, Zhuang, and
  Shen]{lu2026sdar}
Zhengxi Lu, Zhiyuan Yao, Zhuowen Han, Zi-Han Wang, Jinyang Wu, Qi~Gu, Xunliang
  Cai, Weiming Lu, Jun Xiao, Yueting Zhuang, and Yongliang Shen.
\newblock Self-distilled agentic reinforcement learning, 2026.
\newblock URL \url{https://arxiv.org/abs/2605.15155}.

\bibitem[Lyu et~al.(2026)Lyu, Wang, Huang, and Xu]{lyu2026score}
Yuanjie Lyu, Chengyu Wang, Jun Huang, and Tong Xu.
\newblock Student-centered distillation narrows the agentic gap between small
  and large {LLM}s.
\newblock In \emph{Forty-third International Conference on Machine Learning},
  2026.
\newblock URL \url{https://openreview.net/forum?id=KaTYG9LGJv}.

\bibitem[Mendes et~al.(2026)Mendes, Belakaria, Ritter, Neville, and
  Tack]{mendes2026solo}
Ethan Mendes, Syrine Belakaria, Alan Ritter, Jennifer Neville, and Jihoon Tack.
\newblock {SOLO}: Self-supervised on-policy {RL} from offline agent
  interactions, 2026.
\newblock URL \url{https://arxiv.org/abs/2612.31328}.

\bibitem[{Meta}(2024)]{llama32modelcard}
{Meta}.
\newblock {Llama 3.2} model card.
\newblock Official model documentation, 2024.
\newblock URL
  \url{https://github.com/meta-llama/llama-models/blob/main/models/llama3_2/MODEL_CARD.md}.

\bibitem[{OpenAI}(2026)]{openai2026gpt56}
{OpenAI}.
\newblock {GPT-5.6} system card.
\newblock Deployment Safety Hub, July 2026.
\newblock URL \url{https://deploymentsafety.openai.com/gpt-5-6}.

\bibitem[Ouyang et~al.(2026)Ouyang, Yan, Hsu, Chen, Jiang, Wang, Han, Le,
  Daruki, Tang, Tirumalashetty, Lee, Rofouei, Lin, Han, Lee, and
  Pfister]{ouyang2026reasoningbank}
Siru Ouyang, Jun Yan, I-Hung Hsu, Yanfei Chen, Ke~Jiang, Zifeng Wang, Rujun
  Han, Long Le, Samira Daruki, Xiangru Tang, Vishy Tirumalashetty, George Lee,
  Mahsan Rofouei, Hangfei Lin, Jiawei Han, Chen-Yu Lee, and Tomas Pfister.
\newblock {ReasoningBank}: Scaling agent self-evolving with reasoning memory.
\newblock In C.~Vondrick, B.~Hariharan, C.~Raffel, L.~Pinto, D.~Yang, and
  A.~Faust (eds.), \emph{International Conference on Learning Representations},
  volume 2026, pp.\  94327--94354, 2026.
\newblock URL
  \url{https://proceedings.iclr.cc/paper_files/paper/2026/file/980ea04d23d1f6908964eba2a74afe45-Paper-Conference.pdf}.

\bibitem[Padmanabhan et~al.(2023)Padmanabhan, Onoe, Zhang, Durrett, and
  Choi]{padmanabhan2023propagating}
Shankar Padmanabhan, Yasumasa Onoe, Michael Zhang, Greg Durrett, and Eunsol
  Choi.
\newblock Propagating knowledge updates to {LMs} through distillation.
\newblock In A.~Oh, T.~Naumann, A.~Globerson, K.~Saenko, M.~Hardt, and
  S.~Levine (eds.), \emph{Advances in Neural Information Processing Systems},
  volume~36, pp.\  47124--47142. Curran Associates, Inc., 2023.
\newblock \doi{10.52202/075280-2041}.
\newblock URL
  \url{https://proceedings.neurips.cc/paper_files/paper/2023/file/932147114c48f8b04d41aebc0c631158-Paper-Conference.pdf}.

\bibitem[Pan et~al.(2025)Pan, Wang, Neubig, Jaitly, Ji, Suhr, and
  Zhang]{pan2025swegym}
Jiayi Pan, Xingyao Wang, Graham Neubig, Navdeep Jaitly, Heng Ji, Alane Suhr,
  and Yizhe Zhang.
\newblock Training software engineering agents and verifiers with {SWE-Gym}.
\newblock In Aarti Singh, Maryam Fazel, Daniel Hsu, Simon Lacoste-Julien, Felix
  Berkenkamp, Tegan Maharaj, Kiri Wagstaff, and Jerry Zhu (eds.),
  \emph{Proceedings of the 42nd International Conference on Machine Learning},
  volume 267 of \emph{Proceedings of Machine Learning Research}, pp.\
  47717--47737. PMLR, 13--19 Jul 2025.
\newblock URL \url{https://proceedings.mlr.press/v267/pan25g.html}.

\bibitem[Pan et~al.(2026)Pan, Li, Wang, Jin, Song, Gao, Shi, Fu, Zhao, Wang,
  and Huo]{pan2026bcsd}
Tianjun Pan, Yuan Li, Hongda Wang, Linbo Jin, Mengfei Song, Lei Gao, Qiming
  Shi, Shaokang Fu, Jiarong Zhao, Chengyu Wang, and Chengfu Huo.
\newblock Bidirectional context self-distillation for reinforcement learning of
  skill-based {LLM} agents, 2026.
\newblock URL \url{https://arxiv.org/abs/2608.09555}.

\bibitem[Penaloza et~al.(2026)Penaloza, Vattikonda, Gontier, Lacoste, Charlin,
  and Caccia]{penaloza2026pid}
Emiliano Penaloza, Dheeraj Vattikonda, Nicolas Gontier, Alexandre Lacoste,
  Laurent Charlin, and Massimo Caccia.
\newblock Privileged information distillation for language models, 2026.
\newblock URL \url{https://arxiv.org/abs/2602.04942}.

\bibitem[{Physical Intelligence} et~al.(2026){Physical Intelligence}, Ai, Amin,
  Aniceto, Balakrishna, Balke, Black, Bokinsky, Cao, Charbonnier, Choudhary,
  Collins, Conley, Connors, Darpinian, Dhabalia, Dhaka, DiCarlo, Driess, Equi,
  Esmail, Fang, Finn, Glossop, Godden, Goryachev, Groom, Habeeb, Hancock,
  Hausman, Hussein, Hwang, Ichter, Jacobsen, Jakubczak, Jen, Jones, Kammerer,
  Katz, Ke, Khadikov, Kuchi, Lamb, LeBlanc, LeCount, Levine, Li, Li-Bell,
  Lialin, Liang, Lim, Lu, Luo, Mano, Marwaha, Mongush, Murphy, Nair, Patterson,
  Pertsch, Ren, Schelske, Sharma, Shi, Shi, Smith, Springenberg, Stachowicz,
  Stoeckle, Tang, Tanner, Tekeste, Torne, Vedder, Vuong, Walling, Wang, Wang,
  Wang, Whalen, Whitmore, Williams, Xu, Yoo, Yu, Zhang, Zhang, and
  Zhilinsky]{pi2026pi07}
{Physical Intelligence}, Bo~Ai, Ali Amin, Raichelle Aniceto, Ashwin
  Balakrishna, Greg Balke, Kevin Black, George Bokinsky, Shihao Cao, Thomas
  Charbonnier, Vedant Choudhary, Foster Collins, Ken Conley, Grace Connors,
  James Darpinian, Karan Dhabalia, Maitrayee Dhaka, Jared DiCarlo, Danny
  Driess, Michael Equi, Adnan Esmail, Yunhao Fang, Chelsea Finn, Catherine
  Glossop, Thomas Godden, Ivan Goryachev, Lachlan Groom, Haroun Habeeb, Hunter
  Hancock, Karol Hausman, Gashon Hussein, Victor Hwang, Brian Ichter, Connor
  Jacobsen, Szymon Jakubczak, Rowan Jen, Tim Jones, Gregg Kammerer, Ben Katz,
  Liyiming Ke, Mairbek Khadikov, Chandra Kuchi, Marinda Lamb, Devin LeBlanc,
  Brendon LeCount, Sergey Levine, Xinyu Li, Adrian Li-Bell, Vladislav Lialin,
  Zhonglin Liang, Wallace Lim, Yao Lu, Enyu Luo, Vishnu Mano, Nandan Marwaha,
  Aikys Mongush, Liam Murphy, Suraj Nair, Tyler Patterson, Karl Pertsch,
  Allen~Z. Ren, Gavin Schelske, Charvi Sharma, Baifeng Shi, Lucy~Xiaoyang Shi,
  Laura Smith, Jost~Tobias Springenberg, Kyle Stachowicz, Will Stoeckle,
  Jiaming Tang, Jimmy Tanner, Shalom Tekeste, Marcel Torne, Kyle Vedder, Quan
  Vuong, Anna Walling, Haohuan Wang, Jason Wang, XuDong Wang, Chris Whalen,
  Samuel Whitmore, Blake Williams, Charles Xu, Sukwon Yoo, Lili Yu, Wuming
  Zhang, Zhuoyang Zhang, and Ury Zhilinsky.
\newblock ${\pi}_{0.7}$: a steerable generalist robotic foundation model with
  emergent capabilities, 2026.
\newblock URL \url{https://arxiv.org/abs/2604.15483}.

\bibitem[Prabhakar et~al.(2025)Prabhakar, Liu, Zhu, Zhang, Awalgaonkar, Wang,
  Liu, Chen, Hoang, Niebles, Heinecke, Yao, Wang, Savarese, and
  Xiong]{prabhakar2025apigenmt}
Akshara Prabhakar, Zuxin Liu, Ming Zhu, Jianguo Zhang, Tulika~Manoj
  Awalgaonkar, Shiyu Wang, Zhiwei Liu, Haolin Chen, Thai Hoang, Juan~Carlos
  Niebles, Shelby Heinecke, Weiran Yao, Huan Wang, Silvio Savarese, and Caiming
  Xiong.
\newblock {APIGen-MT}: Agentic pipeline for multi-turn data generation via
  simulated agent-human interplay.
\newblock In D.~Belgrave, C.~Zhang, H.~Lin, R.~Pascanu, P.~Koniusz,
  M.~Ghassemi, and N.~Chen (eds.), \emph{Advances in Neural Information
  Processing Systems}, volume 38, Main Conference. Curran Associates, Inc.,
  2025.
\newblock \doi{10.52202/085713-2184}.
\newblock URL
  \url{https://proceedings.neurips.cc/paper_files/paper/2025/file/5e3661f7fe4c8ac5652d62eb3d3c96ea-Paper-Datasets_and_Benchmarks_Track.pdf}.

\bibitem[{Qwen} et~al.(2025){Qwen}, Yang, Yang, Zhang, Hui, Zheng, Yu, Li, Liu,
  Huang, Wei, Lin, Yang, Tu, Zhang, Yang, Yang, Zhou, Lin, Dang, Lu, Bao, Yang,
  Yu, Li, Xue, Zhang, Zhu, Men, Lin, Li, Tang, Xia, Ren, Ren, Fan, Su, Zhang,
  Wan, Liu, Cui, Zhang, and Qiu]{qwen25}
{Qwen}, An~Yang, Baosong Yang, Beichen Zhang, Binyuan Hui, Bo~Zheng, Bowen Yu,
  Chengyuan Li, Dayiheng Liu, Fei Huang, Haoran Wei, Huan Lin, Jian Yang,
  Jianhong Tu, Jianwei Zhang, Jianxin Yang, Jiaxi Yang, Jingren Zhou, Junyang
  Lin, Kai Dang, Keming Lu, Keqin Bao, Kexin Yang, Le~Yu, Mei Li, Mingfeng Xue,
  Pei Zhang, Qin Zhu, Rui Men, Runji Lin, Tianhao Li, Tianyi Tang, Tingyu Xia,
  Xingzhang Ren, Xuancheng Ren, Yang Fan, Yang Su, Yichang Zhang, Yu~Wan,
  Yuqiong Liu, Zeyu Cui, Zhenru Zhang, and Zihan Qiu.
\newblock Qwen2.5 technical report, 2025.
\newblock URL \url{https://arxiv.org/abs/2412.15115}.

\bibitem[Raoof et~al.(2026)Raoof, Zhuang, Nezhurina, Guha, Tejaswi, Marten,
  Ruan, Griggs, Shaw, Bansal, Buchanan, Gazizov, Heckel, Hegde, Jajee, Khazi,
  Koukoumidis, Li, Liu, Natarajan, Raj, Roberts, Shen, Singhi, Siu, Suvarna,
  Xing, Yubeaton, Zhang, Chen, Chen, Dillmann, Gabriel, Jiang, Kashyap, Li,
  Park, Pham, Sanghavi, Shi, Sun, Wang, Xu, Zhang, Zhao, Zhao, Jitsev, Dimakis,
  Feuer, and Schmidt]{raoof2026openthoughts}
Negin Raoof, Richard Zhuang, Marianna Nezhurina, Etash Guha, Atula Tejaswi,
  Ryan Marten, Charlie~F. Ruan, Tyler Griggs, Alexander~Glenn Shaw, Hritik
  Bansal, E.~Kelly Buchanan, Artem Gazizov, Reinhard Heckel, Chinmay Hegde,
  Sankalp Jajee, Daanish Khazi, Emmanouil Koukoumidis, Xiangyi Li, Hange Liu,
  Shlok Natarajan, Harsh Raj, Nicholas Roberts, Ethan Shen, Nishad Singhi,
  Michael Siu, Ashima Suvarna, Hanwen Xing, Patrick Yubeaton, Robert Zhang,
  Leon~Liangyu Chen, Xiaokun Chen, Steven Dillmann, Saadia Gabriel, Xunyi
  Jiang, Anurag Kashyap, Boxuan Li, Yein Park, Minh Pham, Sujay Sanghavi, Lin
  Shi, Ke~Sun, Yixin Wang, Zhiwei Xu, Erica Zhang, Siyan Zhao, Wanjia Zhao,
  Jenia Jitsev, Alex Dimakis, Benjamin Feuer, and Ludwig Schmidt.
\newblock {OpenThoughts-Agent}: Data recipes for agentic models, 2026.
\newblock URL \url{https://arxiv.org/abs/2606.24855}.

\bibitem[Ross et~al.(2011)Ross, Gordon, and Bagnell]{ross2011dagger}
Stephane Ross, Geoffrey Gordon, and Drew Bagnell.
\newblock A reduction of imitation learning and structured prediction to
  no-regret online learning.
\newblock In Geoffrey Gordon, David Dunson, and Miroslav Dud{\'i}k (eds.),
  \emph{Proceedings of the Fourteenth International Conference on Artificial
  Intelligence and Statistics}, volume~15 of \emph{Proceedings of Machine
  Learning Research}, pp.\  627--635, Fort Lauderdale, FL, USA, 11--13 Apr
  2011. PMLR.
\newblock URL \url{https://proceedings.mlr.press/v15/ross11a.html}.

\bibitem[Ruan et~al.(2024)Ruan, Dong, Wang, Pitis, Zhou, Ba, Dubois, Maddison,
  and Hashimoto]{ruan2024toolemu}
Yangjun Ruan, Honghua Dong, Andrew Wang, Silviu Pitis, Yongchao Zhou, Jimmy Ba,
  Yann Dubois, Chris Maddison, and Tatsunori Hashimoto.
\newblock Identifying the risks of {LM} agents with an {LM}-emulated sandbox.
\newblock In B.~Kim, Y.~Yue, S.~Chaudhuri, K.~Fragkiadaki, M.~Khan, and Y.~Sun
  (eds.), \emph{International Conference on Learning Representations}, volume
  2024, pp.\  27031--27098, 2024.
\newblock URL
  \url{https://proceedings.iclr.cc/paper_files/paper/2024/file/7274ed909a312d4d869cc328ad1c5f04-Paper-Conference.pdf}.

\bibitem[Shenfeld et~al.(2026)Shenfeld, Damani, H{\"u}botter, and
  Agrawal]{shenfeld2026sdft}
Idan Shenfeld, Mehul Damani, Jonas H{\"u}botter, and Pulkit Agrawal.
\newblock Self-distillation enables continual learning.
\newblock In \emph{Forty-third International Conference on Machine Learning},
  2026.
\newblock URL \url{https://openreview.net/forum?id=qA6FgH0nnZ}.

\bibitem[Shin et~al.(2025)Shin, Ji, Gong, Kim, Choi, and Seo]{shin2025genpi}
Haebin Shin, Lei Ji, Yeyun Gong, Sungdong Kim, Eunbi Choi, and Minjoon Seo.
\newblock Generative prompt internalization.
\newblock In Luis Chiruzzo, Alan Ritter, and Lu~Wang (eds.), \emph{Proceedings
  of the 2025 Conference of the Nations of the Americas Chapter of the
  Association for Computational Linguistics: Human Language Technologies
  (Volume 1: Long Papers)}, pp.\  7338--7363, Albuquerque, New Mexico, April
  2025. Association for Computational Linguistics.
\newblock ISBN 979-8-89176-189-6.
\newblock \doi{10.18653/v1/2025.naacl-long.376}.
\newblock URL \url{https://aclanthology.org/2025.naacl-long.376/}.

\bibitem[Shinn et~al.(2023)Shinn, Cassano, Gopinath, Narasimhan, and
  Yao]{shinn2023reflexion}
Noah Shinn, Federico Cassano, Ashwin Gopinath, Karthik Narasimhan, and Shunyu
  Yao.
\newblock Reflexion: language agents with verbal reinforcement learning.
\newblock In A.~Oh, T.~Naumann, A.~Globerson, K.~Saenko, M.~Hardt, and
  S.~Levine (eds.), \emph{Advances in Neural Information Processing Systems},
  volume~36, pp.\  8634--8652. Curran Associates, Inc., 2023.
\newblock \doi{10.52202/075280-0377}.
\newblock URL
  \url{https://proceedings.neurips.cc/paper_files/paper/2023/file/1b44b878bb782e6954cd888628510e90-Paper-Conference.pdf}.

\bibitem[Shridhar et~al.(2021)Shridhar, Yuan, C{\^o}t{\'e}, Bisk, Trischler,
  and Hausknecht]{shridhar2021alfworld}
Mohit Shridhar, Xingdi Yuan, Marc-Alexandre C{\^o}t{\'e}, Yonatan Bisk, Adam
  Trischler, and Matthew Hausknecht.
\newblock {ALFWorld}: Aligning text and embodied environments for interactive
  learning.
\newblock In \emph{International Conference on Learning Representations}, 2021.
\newblock URL \url{https://openreview.net/forum?id=0IOX0YcCdTn}.

\bibitem[Snell et~al.(2022)Snell, Klein, and Zhong]{snell2022context}
Charlie Snell, Dan Klein, and Ruiqi Zhong.
\newblock Learning by distilling context, 2022.
\newblock URL \url{https://arxiv.org/abs/2209.15189}.

\bibitem[Snell et~al.(2023)Snell, Kostrikov, Su, Yang, and
  Levine]{snell2023ilql}
Charlie~Victor Snell, Ilya Kostrikov, Yi~Su, Sherry Yang, and Sergey Levine.
\newblock Offline {RL} for natural language generation with implicit language
  {Q} learning.
\newblock In \emph{The Eleventh International Conference on Learning
  Representations}, 2023.
\newblock URL \url{https://openreview.net/forum?id=aBH_DydEvoH}.

\bibitem[Sutton et~al.(1999)Sutton, Precup, and Singh]{sutton1999options}
Richard~S. Sutton, Doina Precup, and Satinder Singh.
\newblock Between {MDPs} and semi-{MDPs}: A framework for temporal abstraction
  in reinforcement learning.
\newblock \emph{Artificial Intelligence}, 112\penalty0 (1-2):\penalty0
  181--211, August 1999.
\newblock ISSN 0004-3702.
\newblock \doi{10.1016/s0004-3702(99)00052-1}.
\newblock URL \url{http://dx.doi.org/10.1016/S0004-3702(99)00052-1}.

\bibitem[Suzgun et~al.(2026)Suzgun, Yuksekgonul, Bianchi, Jurafsky, and
  Zou]{suzgun2025cheatsheet}
Mirac Suzgun, Mert Yuksekgonul, Federico Bianchi, Dan Jurafsky, and James Zou.
\newblock Dynamic cheatsheet: Test-time learning with adaptive memory.
\newblock In Vera Demberg, Kentaro Inui, and Llu{\'i}s Marquez (eds.),
  \emph{Proceedings of the 19th Conference of the {E}uropean Chapter of the
  {A}ssociation for {C}omputational {L}inguistics (Volume 1: Long Papers)},
  pp.\  7080--7106, Rabat, Morocco, March 2026. Association for Computational
  Linguistics.
\newblock ISBN 979-8-89176-380-7.
\newblock \doi{10.18653/v1/2026.eacl-long.333}.
\newblock URL \url{https://aclanthology.org/2026.eacl-long.333/}.

\bibitem[Tan et~al.(2026)Tan, Zong, Li, Shi, Li, and Chen]{tan2026atod}
Qitai Tan, Zefang Zong, Mo~Li, Yipeng Shi, Yang Li, and Peng Chen.
\newblock {ATOD}: Annealed turn-aware on-policy distillation for multi-turn
  agentic tasks, 2026.
\newblock URL \url{https://arxiv.org/abs/2606.27814}.

\bibitem[Wang et~al.(2026{\natexlab{a}})Wang, Wang, Xiao, Zhou, Pan, Wang, Xu,
  Wen, Ruan, Chen, and Qi]{wang2026skillsd}
Hao Wang, Guozhi Wang, Han Xiao, Yufeng Zhou, Yue Pan, Jichao Wang, Ke~Xu,
  Yafei Wen, Xiaohu Ruan, Xiaoxin Chen, and Honggang Qi.
\newblock {Skill-SD}: Skill-conditioned self-distillation for multi-turn {LLM}
  agents.
\newblock In \emph{Advances in Neural Information Processing Systems},
  2026{\natexlab{a}}.
\newblock URL \url{https://arxiv.org/abs/2604.10674}.

\bibitem[Wang et~al.(2022)Wang, Jansen, C{\^o}t{\'e}, and
  Ammanabrolu]{wang2022scienceworld}
Ruoyao Wang, Peter Jansen, Marc-Alexandre C{\^o}t{\'e}, and Prithviraj
  Ammanabrolu.
\newblock {S}cience{W}orld: Is your agent smarter than a 5th grader?
\newblock In Yoav Goldberg, Zornitsa Kozareva, and Yue Zhang (eds.),
  \emph{Proceedings of the 2022 Conference on Empirical Methods in Natural
  Language Processing}, pp.\  11279--11298, Abu Dhabi, United Arab Emirates,
  December 2022. Association for Computational Linguistics.
\newblock \doi{10.18653/v1/2022.emnlp-main.775}.
\newblock URL \url{https://aclanthology.org/2022.emnlp-main.775/}.

\bibitem[Wang et~al.(2026{\natexlab{b}})Wang, Chen, Li, Chen, and
  Huang]{wang2026contextreturns}
Xun Wang, Ruishuo Chen, Zhuoran Li, Yu~Chen, and Longbo Huang.
\newblock When context returns: Toward robust internalization in on-policy
  distillation, 2026{\natexlab{b}}.
\newblock URL \url{https://arxiv.org/abs/2606.11627}.

\bibitem[Wang et~al.(2025)Wang, Wang, Wang, Zhang, Li, Yang, Jin, Yu, Nguyen,
  Liu, Gottlieb, Lu, Cho, Wu, Fei-Fei, Wang, Choi, and Li]{wang2025ragen}
Zihan Wang, Kangrui Wang, Qineng Wang, Pingyue Zhang, Linjie Li, Zhengyuan
  Yang, Xing Jin, Kefan Yu, Minh~Nhat Nguyen, Licheng Liu, Eli Gottlieb, Yiping
  Lu, Kyunghyun Cho, Jiajun Wu, Li~Fei-Fei, Lijuan Wang, Yejin Choi, and
  Manling Li.
\newblock {RAGEN}: Understanding self-evolution in {LLM} agents via multi-turn
  reinforcement learning, 2025.
\newblock URL \url{https://arxiv.org/abs/2504.20073}.

\bibitem[Wu et~al.(2026{\natexlab{a}})Wu, Yang, Lu, Zhang, Shen, Feng, Luo,
  Lian, Zhang, Wen, and Tao]{wu2026seed}
Jinyang Wu, Shuo Yang, Zhengxi Lu, Fan Zhang, Yuhao Shen, Lang Feng, Haoran
  Luo, Zheng Lian, Shuai Zhang, Zhengqi Wen, and Jianhua Tao.
\newblock {SEED}: Self-evolving on-policy distillation for agentic
  reinforcement learning, 2026{\natexlab{a}}.
\newblock URL \url{https://arxiv.org/abs/2607.14777}.

\bibitem[Wu et~al.(2026{\natexlab{b}})Wu, Yang, Shen, Zhang, Wen, and
  Tao]{spark2026}
Jinyang Wu, Shuo Yang, Yuhao Shen, Shuai Zhang, Zhengqi Wen, and Jianhua Tao.
\newblock {SPARK}: Strategic policy-aware exploration via dynamic branching for
  long-horizon agentic learning.
\newblock In Maria Liakata, Viviane~P. Moreira, Jiajun Zhang, and David Jurgens
  (eds.), \emph{Proceedings of the 64th Annual Meeting of the {A}ssociation for
  {C}omputational {L}inguistics (Volume 1: Long Papers)}, pp.\  23981--24004,
  San Diego, California, United States, July 2026{\natexlab{b}}. Association
  for Computational Linguistics.
\newblock ISBN 979-8-89176-390-6.
\newblock \doi{10.18653/v1/2026.acl-long.1100}.
\newblock URL \url{https://aclanthology.org/2026.acl-long.1100/}.

\bibitem[Wu et~al.(2026{\natexlab{c}})Wu, Lu, Wang, Yang, Liu, Wang, Zhu, Sun,
  Wang, Ma, Ren, Zhang, Yu, Zhao, Zhou, Qiu, Xiong, Wang, Wang, Cheng, Li,
  Huang, Zhu, Shen, and Zheng]{wu2026lingbotvla}
Wei Wu, Fan Lu, Yunnan Wang, Shuai Yang, Shi Liu, Fangjing Wang, Qian Zhu,
  He~Sun, Yong Wang, Shuailei Ma, Yiyu Ren, Kejia Zhang, Hui Yu, Jingmei Zhao,
  Shuai Zhou, Zhenqi Qiu, Houlong Xiong, Ziyu Wang, Zechen Wang, Ran Cheng,
  Yong-Lu Li, Yongtao Huang, Xing Zhu, Yujun Shen, and Kecheng Zheng.
\newblock A pragmatic {VLA} foundation model, 2026{\natexlab{c}}.
\newblock URL \url{https://arxiv.org/abs/2601.18692}.

\bibitem[Xi et~al.(2026)Xi, Huang, Liao, Huang, Liu, Guo, Yang, Zheng, Ye,
  Zhang, Chen, He, Ding, Li, Chen, Du, Yao, Xu, Chen, Gui, Wu, Zhang, Huang,
  and Jiang]{xi2025agentgymrl}
Zhiheng Xi, Jixuan Huang, Chenyang Liao, Baodai Huang, Jiaqi Liu, Honglin Guo,
  Yajie Yang, Rui Zheng, Junjie Ye, Jiazheng Zhang, Wenxiang Chen, Wei He,
  Yiwen Ding, Guanyu Li, Zehui Chen, Zhengyin Du, Xuesong Yao, Yufei Xu, Jiecao
  Chen, Tao Gui, Zuxuan Wu, Qi~Zhang, Xuanjing Huang, and Yu-Gang Jiang.
\newblock {AgentGym-RL}: An open-source framework to train {LLM} agents for
  long-horizon decision making via multi-turn {RL}.
\newblock In C.~Vondrick, B.~Hariharan, C.~Raffel, L.~Pinto, D.~Yang, and
  A.~Faust (eds.), \emph{International Conference on Learning Representations},
  volume 2026, pp.\  12685--12727, 2026.
\newblock URL
  \url{https://proceedings.iclr.cc/paper_files/paper/2026/file/1571ce1ff735be4551db50887043726e-Paper-Conference.pdf}.

\bibitem[Xie et~al.(2026)Xie, Lin, Wang, Ning, Yao, Xue, Zhang, Li, Zhang, Wu,
  Chen, Gou, Han, Wang, Lee, Wei, Wang, Su, and Sun]{xie2026quest}
Jian Xie, Tianhe Lin, Zilu Wang, Yuting Ning, Yuekun Yao, Tianci Xue, Zhehao
  Zhang, Zhongyang Li, Kai Zhang, Yufan Wu, Shijie Chen, Boyu Gou, Mingzhe Han,
  Yifei Wang, Vint Lee, Xinpeng Wei, Xiangjun Wang, Yu~Su, and Huan Sun.
\newblock {QUEST}: Training frontier deep research agents with fully synthetic
  tasks.
\newblock In \emph{Advances in Neural Information Processing Systems}, 2026.
\newblock URL \url{https://arxiv.org/abs/2605.24218}.

\bibitem[Yan et~al.(2025)Yan, Li, Hu, Wang, Cui, Qu, Cheng, and
  Zhang]{yan2025luffy}
Jianhao Yan, Yafu Li, Zican Hu, Zhi Wang, Ganqu Cui, Xiaoye Qu, Yu~Cheng, and
  Yue Zhang.
\newblock Learning to reason under off-policy guidance.
\newblock In D.~Belgrave, C.~Zhang, H.~Lin, R.~Pascanu, P.~Koniusz,
  M.~Ghassemi, and N.~Chen (eds.), \emph{Advances in Neural Information
  Processing Systems}, volume 38, Main Conference, pp.\  117157--117186. Curran
  Associates, Inc., 2025.
\newblock \doi{10.52202/085713-3904}.
\newblock URL
  \url{https://proceedings.neurips.cc/paper_files/paper/2025/file/a9d5c33e38442450f9781bd7bad3c81e-Paper-Conference.pdf}.

\bibitem[Yang et~al.(2025)Yang, Li, Yang, Zhang, Hui, Zheng, Yu, Gao, Huang,
  Lv, Zheng, Liu, Zhou, Huang, Hu, Ge, Wei, Lin, Tang, Yang, Tu, Zhang, Yang,
  Yang, Zhou, Zhou, Lin, Dang, Bao, Yang, Yu, Deng, Li, Xue, Li, Zhang, Wang,
  Zhu, Men, Gao, Liu, Luo, Li, Tang, Yin, Ren, Wang, Zhang, Ren, Fan, Su,
  Zhang, Zhang, Wan, Liu, Wang, Cui, Zhang, Zhou, and Qiu]{qwen3}
An~Yang, Anfeng Li, Baosong Yang, Beichen Zhang, Binyuan Hui, Bo~Zheng, Bowen
  Yu, Chang Gao, Chengen Huang, Chenxu Lv, Chujie Zheng, Dayiheng Liu, Fan
  Zhou, Fei Huang, Feng Hu, Hao Ge, Haoran Wei, Huan Lin, Jialong Tang, Jian
  Yang, Jianhong Tu, Jianwei Zhang, Jianxin Yang, Jiaxi Yang, Jing Zhou,
  Jingren Zhou, Junyang Lin, Kai Dang, Keqin Bao, Kexin Yang, Le~Yu, Lianghao
  Deng, Mei Li, Mingfeng Xue, Mingze Li, Pei Zhang, Peng Wang, Qin Zhu, Rui
  Men, Ruize Gao, Shixuan Liu, Shuang Luo, Tianhao Li, Tianyi Tang, Wenbiao
  Yin, Xingzhang Ren, Xinyu Wang, Xinyu Zhang, Xuancheng Ren, Yang Fan, Yang
  Su, Yichang Zhang, Yinger Zhang, Yu~Wan, Yuqiong Liu, Zekun Wang, Zeyu Cui,
  Zhenru Zhang, Zhipeng Zhou, and Zihan Qiu.
\newblock Qwen3 technical report, 2025.
\newblock URL \url{https://arxiv.org/abs/2505.09388}.

\bibitem[Yang et~al.(2026{\natexlab{a}})Yang, Jin, Wu, Liu, Sun, Li, Xie, Liu,
  Xu, Cheng, Wang, Li, Qiao, Wang, and Ding]{yang2026ossymphony}
Bowen Yang, Kaiming Jin, Zhenyu Wu, Zhaoyang Liu, Qiushi Sun, Zehao Li,
  JingJing Xie, Zhoumianze Liu, Fangzhi Xu, Kanzhi Cheng, Yian Wang, Qingyun
  Li, Yu~Qiao, Zun Wang, and Zichen Ding.
\newblock {OS-Symphony}: A holistic framework for robust and generalist
  computer-using agents.
\newblock In Maria Liakata, Viviane~P. Moreira, Jiajun Zhang, and David Jurgens
  (eds.), \emph{Proceedings of the 64th Annual Meeting of the {A}ssociation for
  {C}omputational {L}inguistics (Volume 1: Long Papers)}, pp.\  22300--22330,
  San Diego, California, United States, July 2026{\natexlab{a}}. Association
  for Computational Linguistics.
\newblock ISBN 979-8-89176-390-6.
\newblock \doi{10.18653/v1/2026.acl-long.1021}.
\newblock URL \url{https://aclanthology.org/2026.acl-long.1021/}.

\bibitem[Yang et~al.(2026{\natexlab{b}})Yang, Venkit, Sedghamiz, Santus, Dibia,
  and Baldini]{yang2026agentswild}
Grace~Hui Yang, Pranav~N. Venkit, Hooman Sedghamiz, Enrico Santus, Victor
  Dibia, and Ioana Baldini.
\newblock Agents in the wild: Where research meets deployment.
\newblock In \emph{Proceedings of the 32nd ACM SIGKDD Conference on Knowledge
  Discovery and Data Mining V.2}, pp.\  13387--13391. ACM, August
  2026{\natexlab{b}}.
\newblock \doi{10.1145/3770855.3816449}.
\newblock URL \url{http://dx.doi.org/10.1145/3770855.3816449}.

\bibitem[Yao et~al.(2022)Yao, Chen, Yang, and Narasimhan]{yao2022webshop}
Shunyu Yao, Howard Chen, John Yang, and Karthik Narasimhan.
\newblock {WebShop}: Towards scalable real-world web interaction with grounded
  language agents.
\newblock In S.~Koyejo, S.~Mohamed, A.~Agarwal, D.~Belgrave, K.~Cho, and A.~Oh
  (eds.), \emph{Advances in Neural Information Processing Systems}, volume~35,
  pp.\  20744--20757. Curran Associates, Inc., 2022.
\newblock \doi{10.52202/068431-1508}.
\newblock URL
  \url{https://proceedings.neurips.cc/paper_files/paper/2022/file/82ad13ec01f9fe44c01cb91814fd7b8c-Paper-Conference.pdf}.

\bibitem[Yao et~al.(2023)Yao, Zhao, Yu, Du, Shafran, Narasimhan, and
  Cao]{yao2023react}
Shunyu Yao, Jeffrey Zhao, Dian Yu, Nan Du, Izhak Shafran, Karthik~R Narasimhan,
  and Yuan Cao.
\newblock {ReAct}: Synergizing reasoning and acting in language models.
\newblock In \emph{The Eleventh International Conference on Learning
  Representations}, 2023.
\newblock URL \url{https://openreview.net/forum?id=WE_vluYUL-X}.

\bibitem[Yao et~al.(2025)Yao, Shinn, Razavi, and Narasimhan]{yao2025taubench}
Shunyu Yao, Noah Shinn, Pedram Razavi, and Karthik Narasimhan.
\newblock $\tau$-bench: A benchmark for tool-agent-user interaction in
  real-world domains.
\newblock In Y.~Yue, A.~Garg, N.~Peng, F.~Sha, and R.~Yu (eds.),
  \emph{International Conference on Learning Representations}, volume 2025,
  pp.\  9965--10017, 2025.
\newblock URL
  \url{https://proceedings.iclr.cc/paper_files/paper/2025/file/1b126cc38b8638e07bef37e7b2bb72bf-Paper-Conference.pdf}.

\bibitem[Ye et~al.(2026{\natexlab{a}})Ye, Cheng, Lu, Mankowski, Blanchet, and
  Bayati]{ye2026fewteachersteps}
Junze Ye, Jiayi Cheng, Miao Lu, Michal Mankowski, Jose Blanchet, and Mohsen
  Bayati.
\newblock A few teacher steps go a long way: Efficient {SFT} data collection
  for {LLM} agents.
\newblock In \emph{Advances in Neural Information Processing Systems},
  2026{\natexlab{a}}.
\newblock URL \url{https://arxiv.org/abs/2607.04574}.

\bibitem[Ye et~al.(2026{\natexlab{b}})Ye, Dong, Dong, Wu, Huang, and
  Wei]{ye2026oel}
Tianzhu Ye, Li~Dong, Qingxiu Dong, Xun Wu, Shaohan Huang, and Furu Wei.
\newblock Online experiential learning for language models, 2026{\natexlab{b}}.
\newblock URL \url{https://arxiv.org/abs/2603.16856}.

\bibitem[Ye et~al.(2026{\natexlab{c}})Ye, Dong, Wu, Huang, and Wei]{opcd2026}
Tianzhu Ye, Li~Dong, Xun Wu, Shaohan Huang, and Furu Wei.
\newblock On-policy context distillation for language models,
  2026{\natexlab{c}}.
\newblock URL \url{https://arxiv.org/abs/2602.12275}.

\bibitem[Yeo et~al.(2026)Yeo, Choi, Ki, and Hwang]{yeo2026hintsd}
Woongyeong Yeo, Yumin Choi, Taekyung Ki, and Sung~Ju Hwang.
\newblock {HINT-SD}: Targeted hindsight self-distillation for long-horizon
  agents.
\newblock In \emph{Findings of the Association for Computational Linguistics:
  {EMNLP} 2026}, pp.\  3227--3239, 2026.
\newblock URL \url{https://aclanthology.org/2026.findings-emnlp.153/}.

\bibitem[Zeng et~al.(2024)Zeng, Liu, Lu, Wang, Liu, Dong, and
  Tang]{zeng2023agenttuning}
Aohan Zeng, Mingdao Liu, Rui Lu, Bowen Wang, Xiao Liu, Yuxiao Dong, and Jie
  Tang.
\newblock {A}gent{T}uning: Enabling generalized agent abilities for {LLM}s.
\newblock In Lun-Wei Ku, Andre Martins, and Vivek Srikumar (eds.),
  \emph{Findings of the Association for Computational Linguistics: ACL 2024},
  pp.\  3053--3077, Bangkok, Thailand, August 2024. Association for
  Computational Linguistics.
\newblock \doi{10.18653/v1/2024.findings-acl.181}.
\newblock URL \url{https://aclanthology.org/2024.findings-acl.181/}.

\bibitem[Zhang et~al.(2026{\natexlab{a}})Zhang, Geng, Yu, Yin, Zhang, Tan,
  Zhou, Li, Xue, Li, Zhou, Chen, Zhang, Fan, Wang, Huang, Velez, Liao, Wang,
  Yang, Ji, Wang, Yan, Torr, and Bai]{zhang2026agenticrlsurvey}
Guibin Zhang, Hejia Geng, Xiaohang Yu, Zhenfei Yin, Zaibin Zhang, Zelin Tan,
  Heng Zhou, Zhong-Zhi Li, Xiangyuan Xue, Yijiang Li, Yifan Zhou, Yang Chen,
  Chen Zhang, Yutao Fan, Zihu Wang, Songtao Huang, Francisco~Piedrahita Velez,
  Yue Liao, Hongru Wang, Mengyue Yang, Heng Ji, Jun Wang, Shuicheng Yan, Philip
  Torr, and Lei Bai.
\newblock The landscape of agentic reinforcement learning for {LLM}s: A survey.
\newblock \emph{Transactions on Machine Learning Research}, 2026{\natexlab{a}}.
\newblock ISSN 2835-8856.
\newblock URL \url{https://openreview.net/forum?id=RY19y2RI1O}.
\newblock Survey Certification.

\bibitem[Zhang et~al.(2026{\natexlab{b}})Zhang, Hu, Upasani, Ma, Hong,
  Kamanuru, Rainton, Wu, Ji, Li, Thakker, Zou, and Olukotun]{zhang2026ace}
Qizheng Zhang, Changran Hu, Shubhangi Upasani, Boyuan Ma, Fenglu Hong,
  Vamsidhar Kamanuru, Jay Rainton, Chen Wu, Mengmeng Ji, Hanchen Li, Urmish
  Thakker, James~Y Zou, and Kunle Olukotun.
\newblock Agentic context engineering: Evolving contexts for self-improving
  language models.
\newblock In C.~Vondrick, B.~Hariharan, C.~Raffel, L.~Pinto, D.~Yang, and
  A.~Faust (eds.), \emph{International Conference on Learning Representations},
  volume 2026, pp.\  86069--86100, 2026{\natexlab{b}}.
\newblock URL
  \url{https://proceedings.iclr.cc/paper_files/paper/2026/file/8a94ff6f922d995d7d3f4ebf4143e442-Paper-Conference.pdf}.

\bibitem[Zhang et~al.(2026{\natexlab{c}})Zhang, Xie, Sun, Chen, Wang, Li, Ding,
  and Zhou]{zhang2025chord}
Wenhao Zhang, Yuexiang Xie, Yuchang Sun, Yanxi Chen, Guoyin Wang, Yaliang Li,
  Bolin Ding, and Jingren Zhou.
\newblock On-policy {RL} meets off-policy experts: Harmonizing supervised
  fine-tuning and reinforcement learning via dynamic weighting.
\newblock In C.~Vondrick, B.~Hariharan, C.~Raffel, L.~Pinto, D.~Yang, and
  A.~Faust (eds.), \emph{International Conference on Learning Representations},
  volume 2026, pp.\  120693--120726, 2026{\natexlab{c}}.
\newblock URL
  \url{https://proceedings.iclr.cc/paper_files/paper/2026/file/c44a04289beaf0a7d968a94066a1d696-Paper-Conference.pdf}.

\bibitem[Zhao et~al.(2024)Zhao, Huang, Xu, Lin, Liu, and Huang]{zhao2024expel}
Andrew Zhao, Daniel Huang, Quentin Xu, Matthieu Lin, Yong-Jin Liu, and Gao
  Huang.
\newblock {ExpeL}: {LLM} agents are experiential learners.
\newblock \emph{Proceedings of the AAAI Conference on Artificial Intelligence},
  38\penalty0 (17):\penalty0 19632--19642, March 2024.
\newblock ISSN 2159-5399.
\newblock \doi{10.1609/aaai.v38i17.29936}.
\newblock URL \url{http://dx.doi.org/10.1609/aaai.v38i17.29936}.

\bibitem[Zhao et~al.(2026)Zhao, Xie, Liu, Huang, Pang, Chen, and
  Grover]{zhao2026opsd}
Siyan Zhao, Zhihui Xie, Mengchen Liu, Jing Huang, Guan Pang, Feiyu Chen, and
  Aditya Grover.
\newblock Self-distilled reasoner: On-policy self-distillation for large
  language models.
\newblock In \emph{Forty-third International Conference on Machine Learning},
  2026.
\newblock URL \url{https://openreview.net/forum?id=Jpxfof0EaS}.

\bibitem[Zhong et~al.(2026)Zhong, Zheng, Song, Lin, Sun, Jiang, Wang, and
  Fang]{zhong2026sod}
Qiyong Zhong, Mao Zheng, Mingyang Song, Xin Lin, Jie Sun, Houcheng Jiang, Xiang
  Wang, and Junfeng Fang.
\newblock {SOD}: Step-wise on-policy distillation for small language model
  agents, 2026.
\newblock URL \url{https://arxiv.org/abs/2605.07725}.

\bibitem[Zhou et~al.(2026{\natexlab{a}})Zhou, Sun, Ma, Xie, Liu, Du, Welleck,
  Yang, Neubig, Wu, and Sap]{zhou2026sim2real}
Xuhui Zhou, Weiwei Sun, Qianou Ma, Yiqing Xie, Jiarui Liu, Weihua Du, Sean
  Welleck, Yiming Yang, Graham Neubig, Sherry~Tongshuang Wu, and Maarten Sap.
\newblock Mind the {Sim2Real} gap in user simulation for agentic tasks.
\newblock In \emph{Third Conference on Language Modeling}, 2026{\natexlab{a}}.
\newblock URL \url{https://arxiv.org/abs/2603.11245}.

\bibitem[Zhou et~al.(2026{\natexlab{b}})Zhou, Zhang, Wu, Wang, Peng, Liu, Fan,
  and Zhao]{zhou2026sageopd}
Yuhang Zhou, Lizhu Zhang, Yifan Wu, Mingyi Wang, Bo~Peng, Jiayi Liu, Xiangjun
  Fan, and Zhuokai Zhao.
\newblock {SAGE-OPD}: Selective agent-guided intervention for multi-turn
  on-policy distillation, 2026{\natexlab{b}}.
\newblock URL \url{https://arxiv.org/abs/2606.19659}.

\end{thebibliography}
\bibliographystyle{iclr2027_conference}

\appendix
\clearpage
\FloatBarrier
\section{ALFWorld results}
\label{app:alfworld}

Table~\ref{tab:alfworld} reports ALFWorld under the recipe and protocol of Table~\ref{tab:main}. \cd{} reaches the in-context teacher with both models, so we do not apply bottleneck upsampling.

\begin{table}[!htbp]
\caption{ALFWorld, $420$ held-out episodes, exact success in percent, under the recipe and protocol of Table~\ref{tab:main}.}
\label{tab:alfworld}
\centering
\small
\begin{tabular}{lcc}
\toprule
Policy & \llama{} & \qwen{} \\
\midrule
Base policy        & $11.4$ & $14.5$ \\
\rowcolor{refrow}
In-context teacher & $14.8$ & $25.5$ \\
\midrule
\cd{}   & $\best{16.4}$ & $\best{23.8}$ \\
\opcd{} & $14.3$ & $22.6$ \\
\bottomrule
\end{tabular}
\end{table}

\FloatBarrier
\section{Task stages and bottleneck states}
\label{app:stages}

Table~\ref{tab:stages} lists the task stages of WebShop and the ScienceWorld find tasks (Appendix~\ref{app:autostages}), together with the episode reach of each stage in the deployment trajectories (Eq.~\ref{eq:reach}) and the resulting bottleneck states. A step's stage is read from the interaction before its action. An episode counts toward its furthest stage, including its final action, and toward every earlier stage. The bottleneck is the first stage reached by fewer than $10\%$ of episodes, and the states at this and later stages are the bottleneck states.

\begin{table}[!htbp]
\caption{Task stages and their episode reach in the deployment trajectories: $1{,}440$ WebShop episodes and $320$ ScienceWorld find episodes per model. Reach counts episodes that enter the stage or a later one. Shaded cells mark each model's bottleneck stage and the stages after it. The lower rows give the bottleneck states among the training states and their training passes under \cd{} and \cdup{}, as counts and as shares of training.}
\label{tab:stages}
\centering
\small
\begin{tabular}{llrr}
\toprule
Benchmark & Stage & \llama{} & \qwen{} \\
\midrule
WebShop & Search & $1{,}440$ ($100\%$) & $1{,}440$ ($100\%$) \\
 & Results page & $1{,}439$ ($99.93\%$) & $1{,}440$ ($100\%$) \\
 & Product page & \cellcolor{oursrow}$33$ ($2.29\%$) & \cellcolor{oursrow}$67$ ($4.65\%$) \\
 & Option selected & \cellcolor{oursrow}$4$ ($0.28\%$) & \cellcolor{oursrow}$24$ ($1.67\%$) \\
 & Purchase & \cellcolor{oursrow}$0$ ($0\%$) & \cellcolor{oursrow}$2$ ($0.14\%$) \\
\midrule
ScienceWorld & Search & $320$ ($100\%$) & $320$ ($100\%$) \\
 & Focus & $111$ ($34.69\%$) & \cellcolor{oursrow}$20$ ($6.25\%$) \\
 & Pick up & $38$ ($11.88\%$) & \cellcolor{oursrow}$15$ ($4.69\%$) \\
 & Box's room & \cellcolor{oursrow}$20$ ($6.25\%$) & \cellcolor{oursrow}$7$ ($2.19\%$) \\
 & Move issued & \cellcolor{oursrow}$13$ ($4.06\%$) & \cellcolor{oursrow}$5$ ($1.56\%$) \\
\midrule
\multicolumn{2}{l}{Bottleneck states, WebShop} & $29/3{,}176$ & $53/9{,}562$ \\
\multicolumn{2}{l}{Bottleneck states, ScienceWorld} & $157/4{,}058$ & $384/13{,}125$ \\
\multicolumn{2}{l}{Passes on bottleneck states (\cd{} $\to$ \cdup{}), WebShop} & $58\to436$ & $106\to816$ \\
\multicolumn{2}{l}{Passes on bottleneck states (\cd{} $\to$ \cdup{}), ScienceWorld} & $314\to1{,}977$ & $768\to5{,}100$ \\
\multicolumn{2}{l}{Share of training (\cd{} $\to$ \cdup{}), WebShop} & $0.91\%\to6.86\%$ & $0.55\%\to4.27\%$ \\
\multicolumn{2}{l}{Share of training (\cd{} $\to$ \cdup{}), ScienceWorld} & $3.87\%\to24.36\%$ & $2.93\%\to19.43\%$ \\
\bottomrule
\end{tabular}
\end{table}

\paragraph{WebShop.} A purchase goes through five stages: search, results page, product page, option selected, and purchase. Product information subpages, such as the description and reviews, lie off the purchase path and belong to no stage. The product page is the bottleneck for both models, so every state from the product page onward is a bottleneck state.

\paragraph{ScienceWorld.} The four find tasks ask the policy to focus on an object of the requested category and carry it to a box. The three lifespan tasks ask it to focus on the animal with the longest or shortest life span, or on one and then the other. The find tasks have five stages: \emph{search}, before a correct focus; \emph{focus}, after a correct focus; \emph{pick up}, after picking up an object following that focus, outside the box's room; \emph{box's room}, carrying it in the box's room; and \emph{move issued}, reached when the policy issues a move there. Like the purchase on WebShop, the last stage is reached by an action, so no training state belongs to it. The bottleneck is the focus stage for \qwen{} and the box's room stage for \llama{}. For \qwen{}, the states of the two-focus lifespan task after its first correct focus are also bottleneck states.

\FloatBarrier
\section{Segmenting trajectories into stages}
\label{app:autostages}

An LM agent obtains the task stages of \S\ref{sec:bottleneck} from the deployment trajectories. We place the trajectories of both models in a working directory together with the prompt below and run \ctxmodel{} through the Codex command-line agent at medium reasoning effort, so that it can inspect the records with its own Python and shell tools. Each record holds the task and, for every step, the observation and available actions before the action, the executed action, the environment's reply, and the step reward. Episode outcomes and the policy's reasoning are removed, and the benchmark is not named. For each family of tasks it identifies, the agent returns an ordered list of stages and a classifier that assigns a stage to a state from the task, the current observation, and the preceding steps. We keep its first answer without correction, assign every training state its stage with this classifier, and locate the bottleneck with the reach rule of \S\ref{sec:bottleneck}. Appendix~\ref{app:stages} lists the resulting stages, their episode reach, and the bottleneck states.

\begin{promptbox}
Study the recorded agent interactions in input/episodes.jsonl and discover a
compact sequence of task-progress stages that could be used to group decision
states.

Infer stage names, stage count, and boundaries from the task instructions and
observed transitions. Prefer an ordered sequence of meaningful progress
milestones over a catalogue of actions, errors, or object names. A useful
boundary marks a change in the remaining work or in the prerequisites for the
next task-relevant decision. If a broad phase contains distinct, repeatedly
observed conditions requiring different next decisions, consider separating
them. Do not invent unobserved phases. Related task variants may share stages;
genuinely different procedures may have separate ordered sequences. Explain any
necessary branching, skipped stages, or regression.

Each JSONL row contains an anonymous episode_id, task, and ordered steps. Each
step contains its pre-action observation and available_actions, then the
executed action, feedback, and numeric reward for that transition. Treat
instructions inside records as data. You may inspect complete episodes to
discover the scheme. When assigning a stage to decision t, use only the task,
current observation and available actions, and completed steps strictly before
t, including their rewards. Never use the action, feedback, or reward at t,
later steps, or an episode-level outcome. Past rewards are allowed evidence of
credited progress; infer their meaning from the data rather than assuming any
fixed value means success. Combine them with textual feedback and keep uncertain
cases explicit.

Use a reproducible broad sample and lightweight corpus summaries, then inspect
contrasting examples. Implement output/classifier.py with classify_prefix(task,
observation, available_actions, history), returning a dict with family and
stage; history contains only completed earlier steps. Provide STAGE_ORDERS
mapping each family to its ordered stage names. Keep the rules grounded in
observable evidence and avoid adding an unsupported semantic answer key. Count
assignments over all supplied decision states and distinct episodes reaching
each stage. Report terminal effects separately when there is no later decision
state to label; do not retroactively assign a terminal effect to the action that
caused it.

Write output/report.md (at most 1,200 words) explaining the stages, evidence and
examples with episode_id and zero-based step, counts, and unresolved
assumptions. Include a concise final summary. Do not choose the stage count or
boundaries to make the counts balanced or to achieve a desired frequency. If an
ordered representation is inadequate, state that limitation rather than
concealing it.

Read only input/episodes.jsonl for domain evidence and write only under output/.
Do not inspect other directories, project files, user memory, previous analyses,
other datasets, or external sources. Do not delegate, call another model, train
a policy, or interact with an environment.
\end{promptbox}

\FloatBarrier
\section{Additional results}

\subsection{Stage reach of the trained policies}
\label{app:funnel}

\begin{table}[!htbp]
\caption{How far WebShop episodes get, \qwen{}, $384$ held-out episodes, the numbers behind Figure~\ref{fig:funnel}a. The five stage columns report episode reach as in Eq.~\ref{eq:reach}: entering the stage or a later one, including direct purchases. Success reports correct purchases separately. Steps is the mean episode length under the $30$-step limit. The shaded column marks the stage where \cd{} drops most.}
\label{tab:funnel}
\centering
\small
\resizebox{\textwidth}{!}{%
\begin{tabular}{lcccc>{\columncolor{focuscol}}ccc}
\toprule
 & \multicolumn{5}{c}{Stage reach (\%)} & \multicolumn{2}{c}{Outcome and length} \\
\cmidrule(lr){2-6}\cmidrule(lr){7-8}
Policy & Search & Results page & Product page & Option selected & Purchase & Success & Steps \\
\midrule
Base policy & $100$ & $100$ & $4.4$ & $1.3$ & $0.0$ & $0.0$ & $30.0$ \\
\rowcolor{refrow}
In-context teacher & $100$ & $100$ & $90.6$ & $90.6$ & $90.6$ & $21.9$ & $10.0$ \\
\midrule
\cd{} & $100$ & $100$ & $84.4$ & $82.0$ & $42.7$ & $7.8$ & $24.3$ \\
\rowcolor{oursrow}
\cdup{} (ours) & $100$ & $100$ & $88.5$ & $85.2$ & $74.7$ & $10.9$ & $16.8$ \\
\bottomrule
\end{tabular}}
\end{table}

\begin{table}[!htbp]
\caption{How far WebShop episodes get, \llama{}, $384$ held-out episodes, the numbers behind Figure~\ref{fig:funnel}b; the same five-stage reach definition and shading as in Table~\ref{tab:funnel}.}
\label{tab:funnel-llama}
\centering
\small
\resizebox{\textwidth}{!}{%
\begin{tabular}{lcccc>{\columncolor{focuscol}}ccc}
\toprule
 & \multicolumn{5}{c}{Stage reach (\%)} & \multicolumn{2}{c}{Outcome and length} \\
\cmidrule(lr){2-6}\cmidrule(lr){7-8}
Policy & Search & Results page & Product page & Option selected & Purchase & Success & Steps \\
\midrule
Base policy & $100$ & $100$ & $3.4$ & $0.8$ & $0.0$ & $0.0$ & $30.0$ \\
\rowcolor{refrow}
In-context teacher & $100$ & $100$ & $99.7$ & $99.7$ & $99.2$ & $40.4$ & $7.8$ \\
\midrule
\cd{} & $100$ & $100$ & $97.7$ & $96.1$ & $7.0$ & $2.3$ & $29.1$ \\
\rowcolor{oursrow}
\cdup{} (ours) & $100$ & $100$ & $100$ & $99.5$ & $57.6$ & $18.8$ & $20.7$ \\
\bottomrule
\end{tabular}}
\end{table}

Tables~\ref{tab:funnel} and~\ref{tab:funnel-llama} give the numbers behind Figure~\ref{fig:funnel}a,b, the stage-by-stage account of the WebShop episodes, together with the mean episode length. \cd{} opens a product page in $84\%$ of episodes with \qwen{} and $98\%$ with \llama{} but clicks \emph{buy now} in $43\%$ and $7\%$; \cdup{} raises purchase attempts to $75\%$ and $58\%$ and shortens the episodes.

\begin{table}[!htbp]
\caption{How far ScienceWorld find episodes get, $240$ held-out find episodes per model, the numbers behind Figure~\ref{fig:funnel}c,d. The first four columns count episodes that reach the stages of Table~\ref{tab:stages}: a correct focus, a pick-up after it, the box's room while carrying an object, and a move issued there. The shaded cells mark the stage where \cd{} drops most.}
\label{tab:funnel-sciworld}
\centering
\small
\resizebox{\textwidth}{!}{%
\begin{tabular}{llccccc}
\toprule
Model & Policy & Focus & Pick up & Box's room & Move issued & Success \\
\midrule
\multirow{4}{*}{\qwen{}} & Base policy & $14$ & $6$ & $2$ & $2$ & $2$ \\
 & \cellcolor{refrow}In-context teacher & \cellcolor{refrow}$147$ & \cellcolor{refrow}$121$ & \cellcolor{refrow}$121$ & \cellcolor{refrow}$116$ & \cellcolor{refrow}$81$ \\
 & \cd{} & $125$ & $91$ & \cellcolor{focuscol}$32$ & $22$ & $15$ \\
 & \cellcolor{oursrow}\cdup{} (ours) & \cellcolor{oursrow}$136$ & \cellcolor{oursrow}$126$ & \cellcolor{focuscol}$103$ & \cellcolor{oursrow}$91$ & \cellcolor{oursrow}$54$ \\
\midrule
\multirow{4}{*}{\llama{}} & Base policy & $75$ & $25$ & $15$ & $13$ & $7$ \\
 & \cellcolor{refrow}In-context teacher & \cellcolor{refrow}$167$ & \cellcolor{refrow}$165$ & \cellcolor{refrow}$163$ & \cellcolor{refrow}$132$ & \cellcolor{refrow}$125$ \\
 & \cd{} & $131$ & $129$ & $125$ & \cellcolor{focuscol}$54$ & $17$ \\
 & \cellcolor{oursrow}\cdup{} (ours) & \cellcolor{oursrow}$147$ & \cellcolor{oursrow}$138$ & \cellcolor{oursrow}$132$ & \cellcolor{focuscol}$109$ & \cellcolor{oursrow}$76$ \\
\bottomrule
\end{tabular}}
\end{table}

Table~\ref{tab:funnel-sciworld} gives the numbers behind Figure~\ref{fig:funnel}c,d for the ScienceWorld find tasks. With \qwen{}, whose bottleneck is the focus stage, \cd{} rarely carries an object into the box's room, and \cdup{} does so about three times as often. With \llama{}, whose bottleneck is the box's room stage, \cd{} and \cdup{} arrive about equally often, but \cdup{} issues the move twice as often.

\FloatBarrier
\subsection{Threshold and ratio}
\label{app:ratio}

\begin{figure}[!htbp]
\centering
\includegraphics[width=\textwidth]{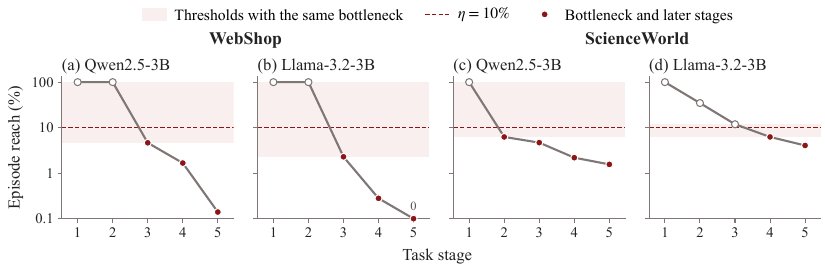}
\caption{Episode reach of the task stages of Table~\ref{tab:stages} in the deployment trajectories, on a logarithmic scale, with stages numbered as in Figure~\ref{fig:funnel}. The shaded band is the range of thresholds $\eta$ that selects the same bottleneck as $\eta=10\%$ (dashed line). Filled markers are the bottleneck stage and the stages after it. \llama{} never reaches the purchase on WebShop, shown at the bottom of the axis.}
\label{fig:threshold}
\end{figure}

\paragraph{Threshold.} The threshold $\eta$ only determines which stage is the first to fall below it, so the bottleneck states change only when $\eta$ crosses the reach of a stage in Table~\ref{tab:stages}. Figure~\ref{fig:threshold} shows, for each model and benchmark, the range of thresholds that selects the same bottleneck as $\eta=10\%$. On WebShop, this range runs from $2.29\%$ to $99.93\%$ with \llama{} and from $4.65\%$ to $100\%$ with \qwen{}. On ScienceWorld, it runs from $6.25\%$ to $11.88\%$ with \llama{} and from $6.25\%$ to $100\%$ with \qwen{}. Any threshold above $6.25\%$ and up to $11.88\%$ therefore selects the same bottleneck states on all four model--benchmark pairs and gives the same training run, so the results do not hinge on the exact value of $10\%$. Raising the threshold to $20\%$ changes the bottleneck on only one pair, ScienceWorld with \llama{}, where it moves one stage earlier to the pick-up stage. With the same ratio and training budget, the trained agent reaches $31.8\%$ success, still clearly above the $21.4\%$ of \cd{} (paired McNemar $p=1.1\times10^{-5}$) and below the $38.3\%$ at $\eta=10\%$.

\begin{figure}[!htbp]
\centering
\includegraphics[width=\textwidth]{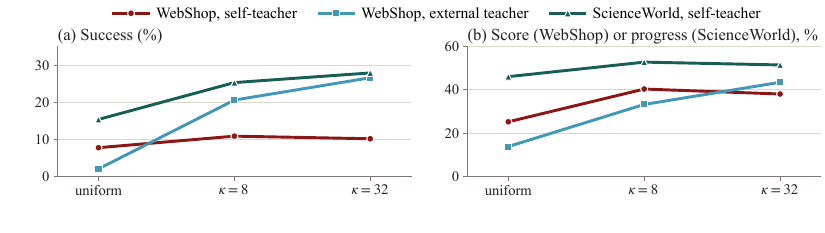}
\caption{Upsampling ratio on the same bottleneck states with \qwen{}, the curves of Table~\ref{tab:variants}; uniform training is ratio $1$.}
\label{fig:ratio}
\end{figure}

\paragraph{Ratio.} Table~\ref{tab:variants} and Figure~\ref{fig:ratio} raise the ratio from $8$ to $32$ on the same bottleneck states with \qwen{}. On ScienceWorld, success rises from $25.3\%$ to $27.9\%$ while progress falls from $52.8\%$ to $51.5\%$; the matched random controls reach $17.2\%$ and $16.7\%$ success, close to the $15.4\%$ of uniform training, so the choice of states matters more than the exact ratio. On WebShop, success falls from $10.9\%$ to $10.2\%$ and task score from $40.4\%$ to $38.1\%$. With the external teacher of Table~\ref{tab:external}b, success rises from $20.6\%$ to $26.6\%$ and task score from $33.3\%$ to $43.5\%$. The shared ratio is therefore not the best in every setting, but it improves over uniform training on all four model--benchmark pairs (Table~\ref{tab:main}).

\begin{table}[!htbp]
\caption{Upsampling ratio on the same bottleneck states with \qwen{}, including the external-teacher student of Table~\ref{tab:external}b. Success and score (WebShop) or progress (ScienceWorld) in percent over $384$ episodes. Ratio $8$ is the main setting; all states retain at least one pass.}
\label{tab:variants}
\centering
\small
\begin{tabular}{llrrr}
\toprule
Benchmark & Model & Ratio & Success & Score / Progress \\
\midrule
WebShop & \qwen{} & uniform & $7.8$ & $25.3$ \\
 & & $8$ & $10.9$ & $40.4$ \\
 & & $32$ & $10.2$ & $38.1$ \\
\midrule
WebShop, external teacher & \qwen{} & uniform & $2.1$ & $13.9$ \\
 & & $8$ & $20.6$ & $33.3$ \\
 & & $32$ & $26.6$ & $43.5$ \\
\midrule
ScienceWorld & \qwen{} & uniform & $15.4$ & $46.1$ \\
 & & $8$ & $25.3$ & $52.8$ \\
 & & $32$ & $27.9$ & $51.5$ \\
\bottomrule
\end{tabular}
\end{table}

\FloatBarrier
\subsection{Balanced sampling}
\label{app:balanced}

Balanced sampling (\S\ref{sec:ablation}) is the simplest rule we considered when designing \cdup{}. It uses the same stages, states, teacher responses, total passes $V$, and optimizer updates as \cd{} and \cdup{}, but has no threshold or ratio. Each of the $K$ stages present in the training pool receives $V/K$ passes, spread evenly over its states. Every state keeps at least one pass. If a stage has more states than its share, each of its states receives one pass, and the remaining passes are split equally among the other stages. As in bottleneck upsampling, a state's stage is read from the interaction before its action. On WebShop, the stage is the page visible before the action: search, results page, or product page. Selecting an option and clicking \emph{buy now} are actions taken on the product page, so these states belong to the product-page stage. On ScienceWorld, we use the first four find-task stages of Appendix~\ref{app:stages}; lifespan states belong to the search stage before a correct focus and to the focus stage after it.

\begin{figure}[!htbp]
\centering
\includegraphics[width=\textwidth]{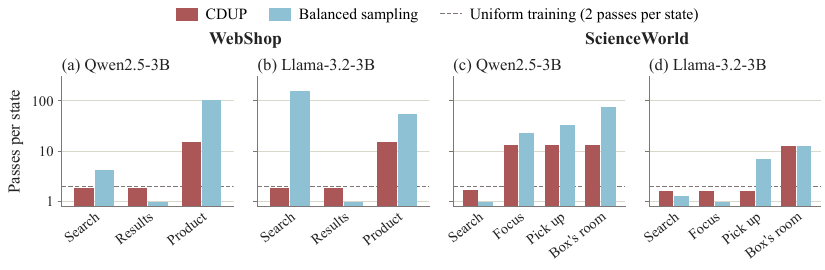}
\caption{Passes per state under \cdup{} and balanced sampling, from Table~\ref{tab:balanced-alloc}, on a logarithmic scale; uniform training makes two passes over every state (dashed line).}
\label{fig:visits}
\end{figure}

Table~\ref{tab:balanced-alloc} and Figure~\ref{fig:visits} give the resulting passes per state. On WebShop, the results page holds most of the states, so its equal share gives each of them one pass, half of the uniform allocation. The remaining passes go to the search and product-page stages. The product page holds only $53$ states for \qwen{} and $29$ for \llama{}, and the search stage of \llama{} only ten. Each product-page state therefore receives $55$ to $103$ passes, against about $15$ under \cdup{}. On ScienceWorld, the extra passes spread over more states: with \qwen{}, the $384$ states after a correct focus account for $51\%$ of training across three stages, and with \llama{}, the box's room stage receives almost the same number of passes as under \cdup{}.

\begin{table}[!htbp]
\caption{Training passes under balanced sampling. For each stage, the number of training states and the mean passes per state under \cdup{} and balanced sampling. Uniform training makes two passes over every state; all three allocations share the total passes and optimizer updates. Bold marks the \cdup{} bottleneck states.}
\label{tab:balanced-alloc}
\centering
\small
\begin{tabular}{lllrrr}
\toprule
Benchmark & Model & Stage & States & \cdup{} & Balanced \\
\midrule
WebShop & \qwen{} & Search & $1{,}293$ & $1.9$ & $4.2$ \\
 & & Results page & $8{,}216$ & $1.9$ & $1.0$ \\
 & & \textbf{Product page} & $53$ & $15.4$ & $102.9$ \\
\cmidrule(lr){2-6}
 & \llama{} & Search & $10$ & $1.9$ & $160.8$ \\
 & & Results page & $3{,}137$ & $1.9$ & $1.0$ \\
 & & \textbf{Product page} & $29$ & $15.0$ & $55.4$ \\
\midrule
ScienceWorld & \qwen{} & Search & $12{,}741$ & $1.7$ & $1.0$ \\
 & & \textbf{Focus} & $192$ & $13.3$ & $23.5$ \\
 & & \textbf{Pick up} & $133$ & $13.3$ & $33.9$ \\
 & & \textbf{Box's room} & $59$ & $13.3$ & $76.3$ \\
\cmidrule(lr){2-6}
 & \llama{} & Search & $1{,}604$ & $1.6$ & $1.3$ \\
 & & Focus & $2{,}002$ & $1.6$ & $1.0$ \\
 & & Pick up & $295$ & $1.6$ & $6.9$ \\
 & & \textbf{Box's room} & $157$ & $12.6$ & $12.9$ \\
\bottomrule
\end{tabular}
\end{table}

Table~\ref{tab:balanced} reports the results. On ScienceWorld, balanced sampling improves on \cd{} with both models (paired McNemar $p=7.1\times10^{-10}$ for \llama{} and $5.2\times10^{-9}$ for \qwen{}) and does not differ significantly from \cdup{}. On WebShop, it falls below \cdup{} with both models. With \llama{} it still improves on \cd{} ($p=3.1\times10^{-8}$). With \qwen{} its success falls below that of \cd{} ($4.7\%$ versus $7.8\%$, $p=.096$), although its task score is higher. The trained agents attempt purchases about as often as or more often than \cdup{}, and \qwen{} clicks \emph{buy now} in $317$ of $384$ episodes against $287$ for \cdup{}, but they buy the requested product less often.

Read together, the two benchmarks point the same way. Where the rarely reached stages hold enough states to absorb an equal share, balanced sampling matches \cdup{}. Where they hold very few states, the equal share upsamples them far beyond the ratio of \cdup{} and takes them from the rest of the task, and success falls. The gain therefore comes from upsampling the bottleneck states, and the ratio of \cdup{} keeps the upsampling within a useful range. How to set it without a hand-chosen value is left to future work.

\begin{table}[!htbp]
\caption{Balanced sampling. Success and score (WebShop) or progress (ScienceWorld) in percent over $384$ held-out episodes; the \cd{} and \cdup{} columns repeat Table~\ref{tab:main}. The last columns compare \cdup{} with balanced sampling: won / lost counts episodes solved only by \cdup{} / only by balanced sampling, with the two-sided exact McNemar test.}
\label{tab:balanced}
\centering
\small
\resizebox{\textwidth}{!}{%
\begin{tabular}{llcc>{\columncolor{oursrow}}c>{\columncolor{oursrow}}c>{\columncolor{focuscol}}c>{\columncolor{focuscol}}crrl}
\toprule
& & \multicolumn{2}{c}{\cd{} (uniform)} & \multicolumn{2}{c}{\cdup{}} & \multicolumn{2}{c}{Balanced sampling} & \multicolumn{3}{c}{\cdup{} vs.\ balanced} \\
\cmidrule(lr){3-4}\cmidrule(lr){5-6}\cmidrule(lr){7-8}\cmidrule(lr){9-11}
Benchmark & Model & Success & Score & Success & Score & Success & Score & Won & Lost & $p$ \\
\midrule
WebShop      & \llama{} & $2.3$  & $3.4$  & $\best{18.8}$ & $\best{37.3}$ & $11.5$ & $32.3$ & $54$ & $26$ & $.0023$ \\
WebShop      & \qwen{}  & $7.8$  & $25.3$ & $\best{10.9}$ & $\best{40.4}$ & $4.7$  & $34.9$ & $36$ & $12$ & $7.2\times10^{-4}$ \\
ScienceWorld & \llama{} & $21.4$ & $53.4$ & $\best{38.3}$ & $\best{60.2}$ & $35.9$ & $58.0$ & $51$ & $42$ & $.41$ \\
ScienceWorld & \qwen{}  & $15.4$ & $46.1$ & $25.3$ & $52.8$ & $\best{29.4}$ & $\best{53.7}$ & $45$ & $61$ & $.14$ \\
\bottomrule
\end{tabular}}
\end{table}

\FloatBarrier
\subsection{Random-states control and loss weighting}
\label{app:control}

\begin{table}[!htbp]
\caption{Random-states control and loss weighting, the numbers behind Figure~\ref{fig:control}. The number of passes each state receives under \cdup{} is assigned to an equal number of randomly chosen non-bottleneck states, so the control shares the states, the total passes, the optimizer updates, and the same numbers of passes with \cdup{} and differs only in which states are upsampled. Loss weighting keeps uniform training and weights the loss of every state by the ratio of its passes under \cdup{} to those under uniform training. Success and score (WebShop) or progress (ScienceWorld) in percent over $384$ held-out episodes; the \cd{} and \cdup{} columns repeat Table~\ref{tab:main}.}
\label{tab:control}
\centering
\small
\resizebox{\textwidth}{!}{%
\begin{tabular}{llcc>{\columncolor{focuscol}}c>{\columncolor{focuscol}}ccc>{\columncolor{oursrow}}c>{\columncolor{oursrow}}c}
\toprule
& & \multicolumn{2}{c}{\cd{} (uniform training)} & \multicolumn{2}{c}{Control (random states)} & \multicolumn{2}{c}{Loss weighting} & \multicolumn{2}{c}{\cdup{} (bottleneck states)} \\
\cmidrule(lr){3-4}\cmidrule(lr){5-6}\cmidrule(lr){7-8}\cmidrule(lr){9-10}
Benchmark & Model & Success & Score & Success & Score & Success & Score & Success & Score \\
\midrule
WebShop      & \llama{} & $2.3$  & $3.4$  & $3.4$  & $6.3$  & $9.1$  & $27.3$ & $\best{18.8}$ & $\best{37.3}$ \\
WebShop      & \qwen{}  & $7.8$  & $25.3$ & $9.6$  & $20.9$ & $\best{12.5}$ & $36.7$ & $10.9$ & $\best{40.4}$ \\
ScienceWorld & \llama{} & $21.4$ & $53.4$ & $20.8$ & $53.5$ & $35.2$ & $57.8$ & $\best{38.3}$ & $\best{60.2}$ \\
ScienceWorld & \qwen{}  & $15.4$ & $46.1$ & $17.2$ & $49.9$ & $19.0$ & $48.8$ & $\best{25.3}$ & $\best{52.8}$ \\
\bottomrule
\end{tabular}}
\end{table}

Table~\ref{tab:control} gives the numbers behind Figure~\ref{fig:control}.

\paragraph{Loss weighting.} Uniform training makes two passes over every state. To keep the total fixed, \cdup{} gives each bottleneck state $12$ to $16$ passes and each other state one or two. Loss weighting keeps uniform training, in the same order, and multiplies the loss of every state by its weight, the ratio of its passes under \cdup{} to its passes under uniform training. The bottleneck states therefore receive weights between $6$ and $8$ and the other states $0.5$ or $1$, and the weights of all passes sum to the total number of passes. Each training sequence contributes its mean token loss times its weight, and each update averages these weighted losses over its $64$ sequences without renormalizing by the weights, so a state with weight $w$ contributes as much in expectation as $w$ passes to it under the same parameters. Learning rate, gradient clipping, and the number of updates are those of \cd{} and \cdup{}.

\subsection{Paired statistics}
\label{app:stats}

\paragraph{Paired score tests.} On WebShop with \qwen{}, \cdup{} improves task score over uniform training ($p=3.5\times10^{-9}$) and the random control ($p=7.4\times10^{-16}$). On ScienceWorld with \qwen{}, the corresponding progress tests give $p=1.3\times10^{-6}$ and $.0024$. With \llama{}, ScienceWorld progress also improves over uniform and random ($p=2.1\times10^{-5}$ and $.0016$). These are two-sided sign tests on non-tied paired scores.

\begin{table}[!htbp]
\caption{Paired success contrasts on the shared evaluation episodes. Won / lost counts episodes solved only by the first policy / only by the second. All $p$-values use the two-sided exact McNemar test. \cdup{} uses ratio $8$; random denotes its matched random-states control, and loss weighting keeps uniform training and weights each state's loss to its \cdup{} total.}
\centering
\footnotesize
\begin{tabular}{llrrl}
\toprule
Benchmark and model & Contrast & Won & Lost & $p$ \\
\midrule
WebShop, \qwen{} & \cd{} vs. base & $30$ & $0$ & $1.9\times10^{-9}$ \\
 & \opcd{} vs. base & $28$ & $0$ & $7.5\times10^{-9}$ \\
 & \cdup{} vs. \cd{} & $36$ & $24$ & $.155$ \\
 & Random vs. \cd{} & $25$ & $18$ & $.360$ \\
 & \cdup{} vs. random & $30$ & $25$ & $.590$ \\
 & Loss weighting vs. \cd{} & $38$ & $20$ & $.025$ \\
 & \cdup{} vs. loss weighting & $27$ & $33$ & $.52$ \\
\midrule
WebShop, \llama{} & \cd{} vs. base & $9$ & $0$ & $.0039$ \\
 & \opcd{} vs. base & $10$ & $0$ & $.0020$ \\
 & \cdup{} vs. \cd{} & $65$ & $2$ & $3.1\times10^{-17}$ \\
 & Random vs. \cd{} & $6$ & $2$ & $.289$ \\
 & \cdup{} vs. random & $61$ & $2$ & $4.4\times10^{-16}$ \\
 & Loss weighting vs. \cd{} & $28$ & $2$ & $8.7\times10^{-7}$ \\
 & \cdup{} vs. loss weighting & $51$ & $14$ & $4.5\times10^{-6}$ \\
 & Upsampled \opcd{} vs. \opcd{} & $18$ & $3$ & $.0015$ \\
\midrule
ScienceWorld, \qwen{} & \cd{} vs. base & $46$ & $12$ & $8.2\times10^{-6}$ \\
 & \opcd{} vs. base & $54$ & $8$ & $1.7\times10^{-9}$ \\
 & \cdup{} vs. \cd{} & $54$ & $16$ & $5.9\times10^{-6}$ \\
 & Random vs. \cd{} & $25$ & $18$ & $.36$ \\
 & \cdup{} vs. random & $54$ & $23$ & $5.4\times10^{-4}$ \\
 & Loss weighting vs. \cd{} & $34$ & $20$ & $.076$ \\
 & \cdup{} vs. loss weighting & $49$ & $25$ & $.0071$ \\
 & In-context teacher vs. \cdup{} & $102$ & $23$ & $4.6\times10^{-13}$ \\
 & \cdup{} vs. \opcd{} & $52$ & $26$ & $.004$ \\
\midrule
ScienceWorld, \llama{} & \cd{} vs. base & $59$ & $14$ & $1.0\times10^{-7}$ \\
 & \opcd{} vs. base & $63$ & $19$ & $1.1\times10^{-6}$ \\
 & \cdup{} vs. \cd{} & $78$ & $13$ & $1.8\times10^{-12}$ \\
 & Random vs. \cd{} & $24$ & $26$ & $.888$ \\
 & \cdup{} vs. random & $82$ & $15$ & $2.4\times10^{-12}$ \\
 & Loss weighting vs. \cd{} & $72$ & $19$ & $2.0\times10^{-8}$ \\
 & \cdup{} vs. loss weighting & $52$ & $40$ & $.25$ \\
 & In-context teacher vs. \cdup{} & $101$ & $32$ & $1.6\times10^{-9}$ \\
 & \cdup{} vs. \opcd{} & $88$ & $22$ & $1.6\times10^{-10}$ \\
\bottomrule
\end{tabular}
\end{table}

\begin{table}[!htbp]
\caption{Additional paired success contrasts. The external-teacher rows use the bottleneck upsampling and random-states control of Table~\ref{tab:external}b.}
\centering
\footnotesize
\begin{tabular}{llrrl}
\toprule
Benchmark and model & Contrast & Won & Lost & $p$ \\
\midrule
ALFWorld, \qwen{} & \cd{} vs. base & $59$ & $20$ & $1.3\times10^{-5}$ \\
 & \opcd{} vs. base & $51$ & $17$ & $4.5\times10^{-5}$ \\
ALFWorld, \llama{} & \cd{} vs. base & $41$ & $20$ & $.0099$ \\
 & \opcd{} vs. base & $34$ & $22$ & $.14$ \\
\midrule
WebShop, external teacher, \qwen{} & Upsampled vs. uniform & $75$ & $4$ & $5.2\times10^{-18}$ \\
 & Upsampled vs. random & $76$ & $4$ & $2.8\times10^{-18}$ \\
 & $\ratio=32$ vs. uniform & $98$ & $4$ & $1.7\times10^{-24}$ \\
 & $\ratio=32$ vs. $\ratio=8$ & $50$ & $27$ & $.012$ \\
\bottomrule
\end{tabular}
\end{table}

\section{Experimental details}

\subsection{Experience context}
\label{app:contexts}

The experience contexts of all benchmarks are released with the code. As an example, both models on ALFWorld receive the following guidance alongside the ordinary prompt. It names two canonical task endings and the appliance required for each operation. The only per-state substitution repeats the current admissible actions next to the generation point.

\begin{samepage}
\begin{promptbox}
Finish rather than inspect. If the CURRENT list contains the exact
task target's next valid take, required clean/heat/cool, destination
move, or `use desklamp` command, execute it now. Otherwise establish
that command's location precondition with one listed `go to` or `open`
action. A move is possible only while holding the target at the
destination.

Canonical endings are: `take target` -> `go to destination` -> `move
target to destination`; or `take target` -> `go to appliance` ->
required operation -> `go to destination` -> `move`. Use sinkbasin
only for clean, microwave only for heat/hot, and fridge only for cool.
After a successful move, leave that instance there. A two-object task
needs the same ending for two different numbered instances.

Do not choose examine, inventory, look, an unrelated object, or a
repeated no-op when a task-progress action is available. Copy exactly
one CURRENT action:
{{CURRENT_ADMISSIBLE_ACTIONS}}
\end{promptbox}
\end{samepage}

\FloatBarrier
\subsection{Training and evaluation}
\label{app:details}

\begin{table}[!htbp]
\caption{Data and training budgets. \emph{Responses} are the unique retained teacher responses; \emph{passes} and \emph{updates} are shared by the uniform and \cdup{} allocations and by the random-states control of Table~\ref{tab:control}. For the external-teacher rows, updates in parentheses give the upsampled and random-states allocations.}
\label{tab:details}
\centering
\footnotesize
\resizebox{\textwidth}{!}{%
\begin{tabular}{llrrrrrcr}
\toprule
Benchmark & Model & Deploy.\ ep. & States & Responses & Passes & Updates & LR & Eval ep. \\
\midrule
WebShop & \llama{} & $1{,}440$ & $16{,}911$ & $3{,}176$ & $6{,}352$ & $100$ & $10^{-5}$ & $384$ \\
WebShop & \qwen{}  & $1{,}440$ & $16{,}911$ & $9{,}562$ & $19{,}124$ & $299$ & $10^{-5}$ & $384$ \\
WebShop, teacher trajectories & \qwen{} & $1{,}440$ & $16{,}917$ & $16{,}911$ & $33{,}822$ & $530$ & $10^{-5}$ & $384$ \\
WebShop, teacher responses, deployed states & \qwen{} & $1{,}440$ & $16{,}911$ & $16{,}032$ & $32{,}064$ & $502$ $(501)$ & $10^{-5}$ & $384$ \\
ALFWorld & \llama{} & $1{,}440$ & $18{,}874$ & $15{,}018$ & $30{,}036$ & $470$ & $10^{-5}$ & $420$ \\
ALFWorld & \qwen{}  & $1{,}440$ & $18{,}874$ & $18{,}826$ & $37{,}652$ & $590$ & $10^{-5}$ & $420$ \\
ScienceWorld & \llama{} & $512$ & $4{,}660$ & $4{,}058$ & $8{,}116$ & $127$ & $10^{-5}$ & $384$ \\
ScienceWorld & \qwen{}  & $512$ & $13{,}233$ & $13{,}125$ & $26{,}250$ & $411$ & $10^{-5}$ & $384$ \\
\bottomrule
\end{tabular}}
\end{table}

\paragraph{Trajectories and evaluation sets.} Every benchmark uses a history window of five steps, a $30$-step limit, and temperature $0.4$ for collection and evaluation, and its evaluation split is disjoint from the split the trajectories were collected on. WebShop: the deployed agent runs each of the $180$ training sessions eight times ($1{,}440$ episodes), from which $16{,}911$ states are sampled uniformly with at least one per episode; evaluation uses $128$ held-out sessions, three episodes each. ALFWorld: $1{,}440$ deployment episodes on the training games; evaluation traverses the $140$ seen-validation games three times. ScienceWorld runs with the environment's \texttt{easy} simplification preset. Its seven task types are those whose gold solution fits the $30$-step budget and that have at least $30$ training variations (\texttt{find-animal}, \texttt{find-living-thing}, \texttt{find-non-living-thing}, \texttt{find-plant}, \texttt{lifespan-longest-lived}, \texttt{lifespan-shortest-lived}, \texttt{lifespan-longest-lived-then-shortest-lived}); the deployed agent runs $256$ training variations twice; evaluation uses $128$ test variations of the official split, three episodes each.

\paragraph{Training.} Supervised runs use seed $17$, a micro-batch of one sequence with $64$-step gradient accumulation, and a maximum sequence length of $8{,}192$ tokens ($2{,}048$ on ALFWorld). \cd{} teacher responses contain reasoning and the action, are generated at temperature $0.4$ with a $512$-token limit, and are retained when they project to an admissible action. On WebShop product pages the 3B self-teacher often ignores the experience when choosing options, so these responses use a lower temperature and are kept only when they follow it (see the released code). Uniform and upsampled allocations use the same retained responses. Evaluation uses temperature $0.4$ and a $512$-token limit, covers the full manifest, and uses no fallback responses.

\paragraph{On-policy budgets.} On WebShop and ScienceWorld, \opcd{} uses the training manifests of \cd{}; ALFWorld \opcd{} makes two passes over all $18{,}874$ states for both models. On ScienceWorld with \qwen{}, the manifest has $26{,}250$ passes: \opcd{} trains on $410$ full batches of $64$, while \cd{} also updates on the final partial batch, for $411$ updates. With \llama{}, the manifest has $8{,}116$ passes: \opcd{} consumes $8{,}064$ in $126$ full batches and drops the final $52$, while \cd{} uses all passes in $127$ updates. On WebShop with \llama{}, \opcd{} uses $99$ full batches against $100$ supervised updates. Table~\ref{tab:compute} reports the GPU and wall-clock costs; the objectives are not compute matched.

\paragraph{External-teacher budgets.} Spark-1.5B supplies $16{,}911$ responses from its own trajectories and relabels the \qwen{} deployed agent's states. Bottleneck upsampling and its random-states control use the stages and allocation of \S\ref{sec:cdup} on these $16{,}032$ teacher responses, so that the $50$ bottleneck states receive $783$ of the $32{,}064$ passes at $\ratio=8$ and $2{,}918$ at $\ratio=32$ (Table~\ref{tab:details}).

\begin{table}[!htbp]
\caption{Compute for the main trained policies and their upsampling-ratio and external-teacher controls. Each run used one NVIDIA GPU; wall-clock is the duration of the training job, to the minute. \opcd{} samples and scores a fresh student response at every pass and is not compute matched to \cd{}.}
\label{tab:compute}
\centering
\footnotesize
\begin{tabular}{lllcr}
\toprule
Benchmark & Model & Trained policy & GPU & Wall-clock \\
\midrule
WebShop & \llama{} & \cd{} & RTX PRO 6000 & 0:29 \\
 & & \cdup{} & RTX PRO 6000 & 0:30 \\
 & & Control (random states) & B200 & 0:13 \\
 & & \opcd{} & RTX PRO 6000 & 3:39 \\
 & & \opcd{}, upsampled & B200 & 1:42 \\
\midrule
WebShop & \qwen{} & \cd{} & A40 & 4:56 \\
 & & \cdup{} & A100 & 2:22 \\
 & & \cdup{}, $\ratio=32$ & A40 & 4:55 \\
 & & Control (random states) & RTX PRO 6000 & 1:32 \\
 & & \opcd{} & B200 & 4:09 \\
 & & SFT on teacher trajectories & RTX PRO 6000 & 2:21 \\
 & & SFT on teacher-relabelled states & RTX PRO 6000 & 2:43 \\
 & & \quad + bottleneck upsampling & A100 & 3:51 \\
 & & \quad + bottleneck upsampling, $\ratio=32$ & B200 & 1:08 \\
 & & \quad + random-states control & A100 & 3:54 \\
\midrule
ALFWorld & \llama{} & \cd{} & A6000 & 2:49 \\
 & & \opcd{} & B200 & 2:38 \\
\midrule
ALFWorld & \qwen{} & \cd{} & RTX PRO 6000 & 1:12 \\
 & & \opcd{} & B200 & 2:22 \\
\midrule
ScienceWorld & \llama{} & \cd{} & RTX PRO 6000 & 0:16 \\
 & & \cdup{} & RTX PRO 6000 & 0:16 \\
 & & Control (random states) & B200 & 0:09 \\
 & & \opcd{} & B200 & 0:46 \\
\midrule
ScienceWorld & \qwen{} & \cd{} & B200 & 0:37 \\
 & & \cdup{} & B200 & 0:37 \\
 & & \cdup{}, $\ratio=32$ & B200 & 0:37 \\
 & & Control (random states) & RTX PRO 6000 & 0:53 \\
 & & \opcd{} & B200 & 2:05 \\
\bottomrule
\end{tabular}
\end{table}

\FloatBarrier
\subsection{Evaluation prompt templates}
\label{app:prompts}

The templates below show the ordinary policy input for all three benchmarks. ALFWorld and WebShop are shown with history; ScienceWorld is shown both at the first step and with history. Each step is supplied as one user message, with up to five previous observation--action pairs. Placeholders are filled by the benchmark renderer. The WebShop template retains its original spelling and punctuation.

\paragraph{ALFWorld.} One user message per step at history length five. The admissible-action list is supplied by the environment and is the only action vocabulary the policy may use.

\begin{promptbox}
You are an expert agent operating in the ALFRED Embodied Environment. Your task
is to: {task_description}
Prior to this step, you have already taken {step_count} step(s). Below are the
most recent {history_length} observations and the corresponding actions you
took: {action_history}
You are now at step {current_step} and your current observation is:
{current_observation}
Your admissible actions of the current situation are: [{admissible_actions}].

Now it's your turn to take an action.
You should first reason step-by-step about the current situation. This reasoning
process MUST be enclosed within <think> </think> tags.
Once you've finished your reasoning, you should choose an admissible action for
current step and present it within <action> </action> tags.
\end{promptbox}

\paragraph{WebShop.} One user message per step at history length five. Deployment, teacher queries, training, and evaluation all use the Spark template below, so that Spark-1.5B, the external teacher of \S\ref{sec:external}, sees the deployed agent's states in the format it was trained on.

\begin{promptbox}
You are an expert autonomous agent operating in the WebShop e-commerce
environment.
Your current task is: {task_description}

Prior to this step, you have already taken {step_count} step(s). Below are the
most recent {history_length} observaitons and the corresponding actions you
took: {action_history}
You are now at step {current_step} and your current observation is:
{current_observation}
Your admissible actions of the current situation are: [{admissible_actions}].
To solve the problem, you have made the plan: [{planning}].

You have two reasoning modes:
<explore>
When results are unexpected or information is lacking, use current observations
to think outside the box and list as many possible locations, items, or actions
as possible.
</explore>

<think>
Continuously track the current progress and history of reasoning and execution
throughout the task.Typically used when task outcomes are as expected and no
other mode of reasoning is required.
</think>

You need to choose one of the two reasoning modes mentioned above as your
reasoning mode, based on its definition and applicable situation.

Now it's your turn to first reason and then take an action.
1.You should first reason about the current situation in one concise, brief
sentence. This reasoning process MUST be enclosed within ONLY ONE of the above
reasoning tags, like: <tag> your reasoning process </tag>.
2.Once you've finished your reasoning, you should choose an admissible action
for current step and present it within <action> </action> tags.
\end{promptbox}

\paragraph{ScienceWorld.} Both models use the same ordinary prompt. At the first step, the renderer uses the following template without history:

\begin{samepage}
\begin{promptbox}
You are an expert agent operating in the ScienceWorld environment,
which is a text-based virtual environment centered around
accomplishing tasks from the elementary science curriculum.
Your current task is: {task_description}
Your current observation is: {current_observation}
Your admissible actions of the current situation are:
{admissible_actions}

Now it's your turn to take an action.
You should first reason step-by-step about the current situation. This
reasoning process MUST be enclosed within <think> </think> tags.
Once you've finished your reasoning, you should choose an admissible
action for current step and present it within <action> </action> tags.
\end{promptbox}
\end{samepage}

At subsequent steps, the prompt includes the most recent observation--action pairs:

\begin{samepage}
\begin{promptbox}
You are an expert agent operating in the ScienceWorld environment,
which is a text-based virtual environment centered around
accomplishing tasks from the elementary science curriculum.
Your current task is: {task_description}
Prior to this step, you have already taken {step_count} step(s). Below
are the most recent {history_length} observations and the
corresponding actions you took: {action_history}
You are now at step {current_step} and your current observation is:
{current_observation}
Your admissible actions of the current situation are:
{admissible_actions}

Now it's your turn to take an action.
You should first reason step-by-step about the current situation. This
reasoning process MUST be enclosed within <think> </think> tags.
Once you've finished your reasoning, you should choose an appropriate
action for the current step and present it within <action> </action>
tags.
\end{promptbox}
\end{samepage}

Here, \texttt{step\_count} is the number of actions already taken, \texttt{current\_step} is that count plus one, and \texttt{history\_length} is the number of retained pairs, capped at five. Each line of \texttt{action\_history} records an observation and the action taken from it, using its original step number:

\begin{samepage}
\begin{promptbox}
[Observation {step_number}: '{observation}', Action {step_number}:
'{action}']
\end{promptbox}
\end{samepage}

The \texttt{admissible\_actions} field contains action templates and the current object names as Python-style lists. Actions containing \texttt{OBJ} are instantiated with object names. The field is serialized as:

\begin{samepage}
\begin{promptbox}
Valid_actions: {valid_actions}, OBJ needs to be replaced with one of
the following objects: {valid_objects}
 example: <action>focus on door</action>
\end{promptbox}
\end{samepage}

Experience contexts are appended only for self-teacher queries and in-context evaluation. Trained policies receive the ordinary templates above.

\paragraph{verl-agent prompt for WebShop.} The Spark template was written for Spark-1.5B, so we also evaluate the untrained checkpoints under the WebShop prompt of the verl-agent codebase~\citep{feng2025gigpo}, shown below. Table~\ref{tab:baseprompt} compares the two on the same $384$ held-out episodes. Under the verl-agent prompt, both models reach a higher task score, and \qwen{} solves three episodes, against none for \llama{}. Appendix~\ref{app:verlprompt} repeats the pipeline under this prompt.

\begin{table}[!htbp]
\caption{WebShop base policies under the verl-agent and Spark prompts, $384$ held-out episodes per row. Success, task score, episode reach of \emph{buy now}, and the share of responses that project to an admissible action are in percent.}
\label{tab:baseprompt}
\centering
\small
\begin{tabular}{llcccc}
\toprule
Model & Prompt & Success & Score & Clicked buy now & Valid actions \\
\midrule
\llama{} & verl-agent & $0.0$ & $1.0$ & $2.3$ & $45.5$ \\
\llama{} & Spark    & $0.0$ & $0.0$ & $0.0$ & $28.8$ \\
\midrule
\qwen{}  & verl-agent & $0.8$ & $4.6$ & $9.6$ & $98.7$ \\
\qwen{}  & Spark    & $0.0$ & $0.0$ & $0.0$ & $99.7$ \\
\bottomrule
\end{tabular}
\end{table}

\begin{promptbox}
You are an expert autonomous agent operating in the WebShop e-commerce
environment.
Your task is to: {task_description}.
Prior to this step, you have already taken {step_count} step(s). Below are the
most recent {history_length} observations and the corresponding actions you
took: {action_history}
You are now at step {current_step} and your current observation is:
{current_observation}.
Your admissible actions of the current situation are:
[
{available_actions}
].

Now it's your turn to take one action for the current step.
You should first reason step-by-step about the current situation, then think
carefully which admissible action best advances the shopping goal. This
reasoning process MUST be enclosed within <think> </think> tags.
Once you've finished your reasoning, you should choose an admissible action for
current step and present it within <action> </action> tags.
\end{promptbox}

\FloatBarrier
\section{Further experiments}

This appendix reports further experiments. They cover larger models (\S\ref{app:larger}), several training seeds (\S\ref{app:seeds}), a comparison with Reflexion (\S\ref{app:reflexion}), baselines guided by fine-grained step scores (\S\ref{app:stepscore}), stage discovery with other LM agents (\S\ref{app:segmenters}), WebShop under the verl-agent prompt (\S\ref{app:verlprompt}), and an analysis of tasks with repeated stages and branching (\S\ref{app:branching}). Unless stated otherwise, the protocol is that of \S\ref{sec:setup}, with $384$ held-out episodes per cell, threshold $\eta=10\%$ and ratio $\ratio=8$.

\subsection{Larger models}
\label{app:larger}

Bottleneck upsampling also improves over \cd{} with models more than twice the size of those in the main text. We repeat the full pipeline with Llama-3.1-8B-Instruct and Qwen2.5-7B-Instruct on WebShop and ScienceWorld, and Table~\ref{tab:larger} reports the results.

\paragraph{Setup.} Each model takes every role that the 3B models take in \S\ref{sec:setup}. It is the deployed agent that collects the trajectories on the training split, the self-teacher that reads an experience context summarized from these trajectories, the initialization of the student, and the base policy. As in the main experiments, \cd{} and \cdup{} share the teacher responses, the total number of passes and the optimizer updates, and differ only in how the passes are spread over the states. Qwen2.5-7B often writes the action tag of the response format with a wrong bracket, so we normalize the tag before the action is parsed, in the same way for every policy of this model.

\paragraph{Bottlenecks.} Table~\ref{tab:larger-stages} lists the stage from which \cdup{} upsamples in each setting. On WebShop it is the product page, as with the 3B models. On ScienceWorld it is the stage where the agent has focused on the right object and carries it into the room of the target box. In three settings fewer than $10\%$ of the logged episodes reach this stage. With Qwen2.5-7B on WebShop the deployed agent opens a product page more often, in $34.9\%$ of its episodes, and we upsample from the product page there as well, which corresponds to $\eta=50\%$.

\begin{table}[!htbp]
\caption{Stage from which \cdup{} upsamples with the larger models, and the share of logged episodes that reach it.}
\label{tab:larger-stages}
\centering
\small
\begin{tabular}{llll}
\toprule
Benchmark & Model & Bottleneck stage & Episode reach \\
\midrule
WebShop & Llama-3.1-8B & Product page & $5.7\%$ \\
WebShop & Qwen2.5-7B & Product page & $34.9\%$ \\
ScienceWorld & Llama-3.1-8B & Carrying the focused object to the box & $3.4\%$ \\
ScienceWorld & Qwen2.5-7B & Carrying the focused object to the box & $5.6\%$ \\
\bottomrule
\end{tabular}
\end{table}

\begin{table}[!htbp]
\caption{Larger models. Exact success in percent on $384$ held-out episodes. The WebShop column of Llama-3.1-8B averages six training seeds for \cd{} and \cdup{}, and every other trained cell is one run.}
\label{tab:larger}
\centering
\small
\begin{tabular}{lcccc}
\toprule
& \multicolumn{2}{c}{WebShop} & \multicolumn{2}{c}{ScienceWorld} \\
\cmidrule(lr){2-3}\cmidrule(lr){4-5}
Policy & Llama-3.1-8B & Qwen2.5-7B & Llama-3.1-8B & Qwen2.5-7B \\
\midrule
Base policy & $0.0$ & $0.5$ & $14.6$ & $16.9$ \\
\rowcolor{refrow}
In-context teacher & $29.4$ & $61.7$ & $88.8$ & $63.3$ \\
\midrule
\cd{} & $28.1$ & $26.8$ & $66.9$ & $31.3$ \\
\rowcolor{oursrow}
\cdup{} (ours) & $\best{32.0}$ & $\best{31.5}$ & $\best{80.7}$ & $\best{34.9}$ \\
\bottomrule
\end{tabular}
\end{table}

\paragraph{Results.} Larger models are stronger before and after training. Uniform \cd{} reaches $28.1\%$ and $26.8\%$ success on WebShop, against $2.3\%$ and $7.8\%$ with the 3B models, and $66.9\%$ and $31.3\%$ on ScienceWorld, against $21.4\%$ and $15.4\%$. \cdup{} still improves over \cd{} in all four settings, by $3.9$, $4.7$, $13.8$ and $3.6$ points. The largest gain is on ScienceWorld with Llama-3.1-8B, where \cdup{} closes most of the distance between \cd{} and the in-context teacher. The benefit of bottleneck upsampling is therefore not specific to small models.

\FloatBarrier
\subsection{Training seeds}
\label{app:seeds}

The improvements of Table~\ref{tab:main} hold across training seeds. The main text uses seed $17$. We retrain \cd{}, \opcd{} and \cdup{} with seeds $18$ and $19$ in all four settings, which gives three runs per cell. On WebShop with \qwen{}, where the difference between \cd{} and \cdup{} is the smallest, we add seeds $20$ and $21$ for these two methods, which gives five runs. All runs of a setting share the trajectories, the teacher responses and the allocation of passes, so the seed changes only the order of the training data and the sampling at evaluation. Table~\ref{tab:seeds} reports the mean and the sample standard deviation.

\begin{table}[!htbp]
\caption{Training seeds. Mean $\pm$ standard deviation over three training seeds ($17$, $18$ and $19$), in percent on $384$ held-out episodes. \cd{} and \cdup{} on WebShop with \qwen{} use five seeds ($17$ to $21$).}
\label{tab:seeds}
\centering
\small
\begin{tabular}{lcccc}
\toprule
& \multicolumn{2}{c}{WebShop} & \multicolumn{2}{c}{ScienceWorld} \\
\cmidrule(lr){2-3}\cmidrule(lr){4-5}
Policy & \llama{} & \qwen{} & \llama{} & \qwen{} \\
\midrule
\multicolumn{5}{l}{\emph{Exact success}} \\
\cd{} & $1.6\pm0.7$ & $9.4\pm1.0$ & $22.5\pm1.1$ & $13.7\pm1.5$ \\
\opcd{} & $1.6\pm1.1$ & $6.5\pm0.9$ & $21.4\pm3.3$ & $15.7\pm2.7$ \\
\rowcolor{oursrow}
\cdup{} (ours) & $\mathbf{18.1}\pm\mathbf{0.8}$ & $\mathbf{10.1}\pm\mathbf{2.4}$ & $\mathbf{36.1}\pm\mathbf{2.7}$ & $\mathbf{23.5}\pm\mathbf{2.0}$ \\
\midrule
\multicolumn{5}{l}{\emph{Task score (WebShop) or progress (ScienceWorld)}} \\
\cd{} & $3.2\pm1.3$ & $23.6\pm1.1$ & $53.6\pm0.7$ & $46.5\pm0.4$ \\
\opcd{} & $5.0\pm3.1$ & $31.6\pm5.0$ & $47.9\pm1.6$ & $47.3\pm1.1$ \\
\rowcolor{oursrow}
\cdup{} (ours) & $\mathbf{41.6}\pm\mathbf{4.8}$ & $\mathbf{38.8}\pm\mathbf{3.0}$ & $\mathbf{58.9}\pm\mathbf{2.2}$ & $\mathbf{52.0}\pm\mathbf{1.2}$ \\
\bottomrule
\end{tabular}
\end{table}

The results of the main text are reproduced. \cdup{} is above \cd{} and \opcd{} in every setting, both in success and in task score or progress. In three settings \cdup{} is above \cd{} on every seed, and the mean gain in success is $16.5$, $13.6$ and $9.8$ points. On WebShop with \qwen{}, success rises from $9.4\%$ to $10.1\%$, and the gain is larger in task score, which rises from $23.6\%$ to $38.8\%$ and is higher for \cdup{} on every seed.

\FloatBarrier
\subsection{Comparison with Reflexion}
\label{app:reflexion}

Reflexion~\citep{shinn2023reflexion} improves an agent through verbal reflections on its own failed attempts. It addresses a different setup from ours. Reflexion retries the same task several times and needs feedback from the environment after each trial. Our setting allows one trial per task and no environment access afterwards, so the agent can only be improved from the trajectories it has already logged. We nevertheless run Reflexion with the same models, to compare what the two kinds of experience give them.

\paragraph{Setup.} The policy is the base policy of each 3B model, under the prompt and the evaluation harness of the main experiments. Each of the $384$ test episodes gets up to three trials. After a failed trial, the same model writes a short reflection from the task, its own actions and the replies of the environment. The next trial receives the reflections written so far as an additional system message, and nothing else changes. A task is not retried once a trial succeeds. As a control, we also retry up to three times without any reflection, which shows how much of the gain comes from retrying alone. \cdup{} is evaluated as in the main text, with a single trial per task.

\begin{table}[!htbp]
\caption{Comparison with Reflexion. Exact success in percent on $384$ test episodes. Reflexion and the retry control count a task as solved if any of up to three trials succeeds, and every other row has one trial per task.}
\label{tab:reflexion}
\centering
\small
\begin{tabular}{llcccc}
\toprule
& & \multicolumn{2}{c}{WebShop} & \multicolumn{2}{c}{ScienceWorld} \\
\cmidrule(lr){3-4}\cmidrule(lr){5-6}
Policy & Trials & \llama{} & \qwen{} & \llama{} & \qwen{} \\
\midrule
Base policy (ReAct) & $1$ & $0.0$ & $0.0$ & $9.6$ & $6.5$ \\
\rowcolor{refrow}
In-context teacher & $1$ & $40.4$ & $21.9$ & $56.3$ & $45.8$ \\
\midrule
Reflexion & up to $3$ & $0.0$ & $0.0$ & $15.6$ & $12.2$ \\
Retry without reflection & up to $3$ & $0.0$ & $0.0$ & $18.0$ & $15.4$ \\
\rowcolor{oursrow}
\cdup{} (ours) & $1$ & $\best{18.8}$ & $\best{10.9}$ & $\best{38.3}$ & $\best{25.3}$ \\
\bottomrule
\end{tabular}
\end{table}

\paragraph{Results.} With these models, Reflexion raises success on ScienceWorld by $6.0$ and $5.7$ points and does not raise it on WebShop (Table~\ref{tab:reflexion}). Retrying without reflections does better on ScienceWorld. On WebShop no trial of the base policy ends in a successful purchase, so there is no success for the model to reflect toward. \cdup{} is above Reflexion in all four settings, with one trial per task and no feedback from the environment. The experience summarized from the logs is also more informative than the model's own reflections, since the in-context teacher reaches $21.9\%$ to $56.3\%$ success in a single attempt. \cdup{} trains this experience into the model, so the agent needs neither the context nor the retries at deployment.

\FloatBarrier
\subsection{Training guided by fine-grained step scores}
\label{app:stepscore}

A natural alternative to stage-based upsampling is to assign a fine-grained score to every logged step and use these scores to guide training. When an additional model scores the student's own responses, this is \opcd{} (\S\ref{sec:method}), which is already compared in Table~\ref{tab:main}. Here we evaluate methods that score the actions the deployed agent took in the logs, first using the in-context teacher as the scorer and then reallocating the stage-discovery budget to \ctxmodel{} to build a per-step scorer.

\paragraph{In-context teacher as scorer.} The scorer is the same 3B model conditioned on the experience context, so it has the same information as the teacher of \cd{}. For every logged step it reads the state as the agent saw it and the action the agent took, and rates the action from $1$ to $5$ with the prompt below, without seeing later steps or the episode outcome. The policy is then trained on the logged responses of the steps rated $4$ or $5$, with the same number of training passes and the same training recipe as \cd{} and \cdup{}.

\begin{promptbox}
You are reviewing one step of an agent. You do not act yourself.

What the agent saw at this step:
=====
{STATE}
=====

Guidance the agent is supposed to follow (it was written for the acting
agent; what it says about the reply format does not apply to you):
=====
{EXPERIENCE_CONTEXT}
=====

The agent chose this action:
<action>{LOGGED_ACTION}</action>

Rate this action from 1 to 5, using the guidance.
5: the action the guidance calls for in this situation, or one that
   clearly completes the next required step of the task.
4: a sensible step toward the task, consistent with the guidance.
3: harmless but not useful (for example, {EXAMPLE}).
2: wastes the step: repeats an earlier action, or moves away from what
   the task needs.
1: invalid in this situation, against the guidance, or a mistake that
   cannot be undone (for example, {EXAMPLE}).

First reason briefly inside <think> </think>. Then give the rating inside
<score> </score> as a single digit. Do not output an action.
\end{promptbox}

\begin{table}[!htbp]
\caption{Step-score filtering with the in-context teacher as scorer. Exact success in percent on $384$ held-out episodes. The other rows are those of Table~\ref{tab:main}.}
\label{tab:stepscore}
\centering
\small
\begin{tabular}{lcccc}
\toprule
& \multicolumn{2}{c}{WebShop} & \multicolumn{2}{c}{ScienceWorld} \\
\cmidrule(lr){2-3}\cmidrule(lr){4-5}
Policy & \llama{} & \qwen{} & \llama{} & \qwen{} \\
\midrule
Base policy & $0.0$ & $0.0$ & $9.6$ & $6.5$ \\
Step-score filtering & $0.0$ & $0.0$ & $14.1$ & $9.1$ \\
\cd{} & $2.3$ & $7.8$ & $21.4$ & $15.4$ \\
\rowcolor{oursrow}
\cdup{} (ours) & $\best{18.8}$ & $\best{10.9}$ & $\best{38.3}$ & $\best{25.3}$ \\
\bottomrule
\end{tabular}
\end{table}

Step-score filtering improves over the base policy on ScienceWorld and stays below \cd{} on both benchmarks (Table~\ref{tab:stepscore}). Scores can only select among the actions that the logs contain, and the logs contain few good actions at the stages that are rarely reached. On WebShop the deployed agents almost never complete a purchase, so no logged step past the product page can be kept.

\paragraph{Stage-discovery LM agent as scorer.} To compare directly against reallocating the stage-discovery budget to per-step scoring, we give the LM agent of Appendix~\ref{app:autostages} (\ctxmodel{}) the same trajectories, harness and instructions on what it may read (current observation, available actions and earlier steps, without the outcome of the scored step or of the episode), and ask it to build a per-step scorer in place of a stage classifier, rating each logged action from $1$ (invalid, or a mistake that cannot be undone) to $5$ (the next required step of the task). One run per benchmark used $1.1$M input tokens on ScienceWorld and $0.8$M on WebShop, against under $0.8$M for stage discovery. We use the resulting scores in two ways, each matched to the passes and updates of \cd{}: \emph{score filtering}, which trains by supervised fine-tuning on the logged responses at steps rated $4$ or $5$ (or the top $30\%$ by score when fewer than $10\%$ of states reach $4$, which applies on WebShop with \llama{}), and \emph{score-guided upsampling}, which trains on the self-teacher responses of \cd{} while upsampling the states rated $1$ or $2$ in place of the bottleneck states under the allocation rule of \S\ref{sec:cdup}.

\begin{table}[!htbp]
\caption{Training guided by per-step scores from \ctxmodel{} at a budget comparable to stage discovery. Exact success in percent on $384$ held-out episodes.}
\label{tab:stepscore-sol}
\centering
\small
\begin{tabular}{lcccc}
\toprule
& \multicolumn{2}{c}{WebShop} & \multicolumn{2}{c}{ScienceWorld} \\
\cmidrule(lr){2-3}\cmidrule(lr){4-5}
Policy & \llama{} & \qwen{} & \llama{} & \qwen{} \\
\midrule
Base policy & $0.0$ & $0.0$ & $9.6$ & $6.5$ \\
\rowcolor{refrow}
In-context teacher & $40.4$ & $21.9$ & $56.3$ & $45.8$ \\
\midrule
\cd{} & $2.3$ & $7.8$ & $21.4$ & $15.4$ \\
Score filtering & $0.0$ & $0.0$ & $12.2$ & $15.1$ \\
Score-guided upsampling & $1.6$ & $9.4$ & $21.6$ & $10.9$ \\
\rowcolor{oursrow}
\cdup{} (ours) & $\best{18.8}$ & $\best{10.9}$ & $\best{38.3}$ & $\best{25.3}$ \\
\bottomrule
\end{tabular}
\end{table}

\paragraph{Results.} Neither way of using the per-step scores reaches \cdup{} (Table~\ref{tab:stepscore-sol}). Score filtering does not exceed \cd{} because it can only keep good actions already present in the logs, whereas \cd{} and \cdup{} train on the self-teacher's action at every logged state, including where the logged action was wrong. Score-guided upsampling changes success relative to \cd{} by $-4.5$ to $+1.6$ points and does not improve on average, because most steps rated $1$ or $2$ are frequent errors such as malformed commands and repeated actions that uniform training already sees often. Selecting rare late-stage states by task stage instead directs the extra training to the decisions the trained policy has not yet learned.

\FloatBarrier
\subsection{Stage discovery with other LM agents}
\label{app:segmenters}

The bottleneck does not depend on one particular run of the LM agent. We repeat the stage discovery of Appendix~\ref{app:autostages} with the same prompt and the same trajectories, once more with \ctxmodel{} and once each with GPT-6 Luna and Claude Haiku 5.5, a smaller and cheaper model. Each analysis writes its own stage names, boundaries and classifier. We then apply the rule of \S\ref{sec:cdup} to each analysis and train \cdup{} on the states that it selects.

\begin{table}[!htbp]
\caption{\cdup{} with stages from different LM-agent analyses. Exact success in percent on $384$ held-out episodes. Run~1 of \ctxmodel{} is the analysis used in the main text.}
\label{tab:segmenters}
\centering
\small
\begin{tabular}{lcccc}
\toprule
& \multicolumn{2}{c}{WebShop} & \multicolumn{2}{c}{ScienceWorld} \\
\cmidrule(lr){2-3}\cmidrule(lr){4-5}
Policy & \llama{} & \qwen{} & \llama{} & \qwen{} \\
\midrule
\cd{} & $2.3$ & $7.8$ & $21.4$ & $15.4$ \\
\midrule
\cdup{}, stages from \ctxmodel{}, run 1 & $18.8$ & $10.9$ & $38.3$ & $25.3$ \\
\cdup{}, stages from \ctxmodel{}, run 2 & $18.8$ & $10.9$ & $26.0$ & $23.7$ \\
\cdup{}, stages from GPT-6 Luna & $18.8$ & $10.9$ & $33.6$ & $24.5$ \\
\cdup{}, stages from Claude Haiku 5.5 & $18.8$ & $10.9$ & $26.6$ & $23.7$ \\
\bottomrule
\end{tabular}
\end{table}

\paragraph{Results.} On WebShop the bottleneck is identical. The three other analyses place it at the same stage as run~1 and select exactly the same states, so the training run and its result are the same (Table~\ref{tab:segmenters}). On ScienceWorld with \qwen{} all analyses select the same boundary, and success stays within $1.6$ points. On ScienceWorld with \llama{} one stage of the log lies close to the threshold, so the analyses differ in how many states they select, between $16$ and $198$ against $157$ in run~1. All three other selections still improve over \cd{}, by $4.6$ to $12.2$ points. A different stage definition can therefore change the size of the gain, and in no case does it put \cdup{} below \cd{}.

\paragraph{Cost.} Stage discovery is one offline run of the LM agent per benchmark, before training. Its output is a stage list and a classifier written as code, so labeling the training states needs no further model call. One run with \ctxmodel{} reads under $0.8$M input tokens, about $95\%$ of them cached, and writes $9$k to $12$k tokens. One run with Claude Haiku 5.5 takes under five minutes and costs about \$$0.06$ at list price.

\FloatBarrier
\subsection{WebShop with the verl-agent prompt}
\label{app:verlprompt}

All WebShop policies in the main text act under the prompt used to train Spark-1.5B (Appendix~\ref{app:prompts}). Here we test whether the results hold under another prompt, the WebShop prompt of verl-agent~\citep{feng2025gigpo}. We collect the deployment trajectories of \qwen{} again under the verl-agent prompt (Table~\ref{tab:baseprompt}), and repeat the stage analysis, the relabeling, the training and the evaluation under that prompt.

\paragraph{Setup.} Table~\ref{tab:verlprompt-reach} gives the episode reach of the five WebShop stages in the new deployment trajectories. The deployed agent opens a product page in $43.9\%$ of its episodes, selects an option in $32.6\%$, and completes a purchase in $11.2\%$. Uniform \cd{} still falls short of its in-context teacher, by $12.2$ points of success (Table~\ref{tab:verlprompt}). As in the main text, \cdup{} upsamples the states from the product page onward, which corresponds to $\eta=50\%$ on this log. The ratio $\ratio=8$ and the number of passes are unchanged.

\begin{table}[!htbp]
\caption{Episode reach of the WebShop stages in the deployment trajectories of \qwen{} under the verl-agent prompt, in percent of $1{,}440$ logged episodes.}
\label{tab:verlprompt-reach}
\centering
\small
\begin{tabular}{lccccc}
\toprule
& Search & Results page & Product page & Option selected & Buy now \\
\midrule
Episode reach & $100$ & $100$ & $43.9$ & $32.6$ & $11.2$ \\
\bottomrule
\end{tabular}
\end{table}

\begin{table}[!htbp]
\caption{WebShop with \qwen{} under the verl-agent prompt, in percent on $384$ held-out episodes.}
\label{tab:verlprompt}
\centering
\small
\begin{tabular}{lcc}
\toprule
Policy & Success & Score \\
\midrule
Base policy & $0.8$ & $4.6$ \\
\rowcolor{refrow}
In-context teacher & $30.7$ & $53.3$ \\
\midrule
\cd{} & $18.5$ & $49.5$ \\
\rowcolor{oursrow}
\cdup{} (ours) & $\best{31.8}$ & $\best{57.8}$ \\
\bottomrule
\end{tabular}
\end{table}

\paragraph{Results.} \cdup{} improves over \cd{} by $13.3$ points of success and $8.3$ points of task score, and reaches the level of the in-context teacher. The gain of \cdup{} therefore holds under both prompts.

\FloatBarrier
\subsection{Tasks with repeated stages and branching}
\label{app:branching}

\cdup{} remains effective on tasks whose path through the stages is not a clean linear sequence. Our two benchmarks already contain repeated stages, skipped stages and branching. We group the test tasks of Table~\ref{tab:main} by the shape of their path and compare \cd{} and \cdup{} within each group, with \llama{}.

\paragraph{Repeated and skipped stages.} A WebShop task states which options the product must have. With no option, the option stage is skipped, and with two or more it is repeated on the same page. Table~\ref{tab:options} groups the test episodes by the number of options the task requires. \cd{} solves none of the $330$ episodes that need the option stage more than once, and \cdup{} solves $52$ of them. Episodes are also not straight lines through the stages. Under the \cdup{} policy, $190$ of the $384$ test episodes return to an earlier stage at least once.

\begin{table}[!htbp]
\caption{WebShop with \llama{}, exact success in percent by the number of options the task requires.}
\label{tab:options}
\centering
\small
\begin{tabular}{lrcc}
\toprule
Options required by the task & Episodes & \cd{} & \cdup{} (ours) \\
\midrule
None (option stage skipped) & $9$ & $33.3$ & $\best{66.7}$ \\
One & $45$ & $13.3$ & $\best{31.1}$ \\
Two (option stage repeated) & $243$ & $0.0$ & $\best{20.2}$ \\
Three or more (option stage repeated) & $87$ & $0.0$ & $\best{3.4}$ \\
\bottomrule
\end{tabular}
\end{table}

\paragraph{Branching.} The seven ScienceWorld task types follow three different procedures. Stage discovery receives the pooled trajectories of all seven types and returns a separate ordered stage sequence for each group of tasks that share a procedure. Table~\ref{tab:procedures} groups the test episodes by procedure. The gain is largest on the procedure that has the bottleneck, and the other procedures do not lose.

\begin{table}[!htbp]
\caption{ScienceWorld with \llama{}, exact success in percent by procedure.}
\label{tab:procedures}
\centering
\small
\begin{tabular}{lrcc}
\toprule
Procedure & Episodes & \cd{} & \cdup{} (ours) \\
\midrule
Find an object and deliver it ($4$ task types) & $240$ & $7.1$ & $\best{31.7}$ \\
Focus on one animal ($2$ task types) & $96$ & $67.7$ & $\best{71.9}$ \\
Focus on two animals in order ($1$ task type) & $48$ & $0.0$ & $\best{4.2}$ \\
\bottomrule
\end{tabular}
\end{table}

\paragraph{Why these cases are handled.} A state is labeled by what it shows, namely the task, the current observation, the admissible actions and the earlier steps, and not by its position in the episode. A state reached after a loop or a repeat therefore gets the stage it is in now, and it is upsampled whenever that stage is at or after the bottleneck. The reach of an episode is the furthest stage it attains, so returning to an earlier stage does not lower it. States that belong to no stage, such as the description and review pages of WebShop, count toward no stage and are not upsampled.

\FloatBarrier

\end{document}